\documentclass{article}

\usepackage[main, final]{neurips_2026}

\usepackage[utf8]{inputenc} 
\usepackage[T1]{fontenc}    
\usepackage{hyperref}       
\usepackage{url}            
\usepackage{booktabs}       
\usepackage{amsfonts}       
\usepackage{nicefrac}       
\usepackage{microtype}      
\usepackage{xcolor}         

\usepackage{graphicx}
\usepackage{subcaption}
\usepackage{multirow}
\usepackage{makecell}
\usepackage{algorithm}
\usepackage{algorithmic}  
\usepackage{pgfplots}
\pgfplotsset{compat=1.18}
\usepackage{tikz}
\usepackage{seqsplit}
\usepackage{array}
\usepackage{amsmath}
\usepackage{amssymb}
\usepackage{mathtools}
\usepackage{amsthm}
\usepackage{wrapfig}

\DeclareMathOperator*{\argmin}{arg\,min}

\usepackage[capitalize,noabbrev]{cleveref}

\theoremstyle{plain}
\newtheorem{theorem}{Theorem}[section]
\newtheorem{proposition}[theorem]{Proposition}

\theoremstyle{definition}
\newtheorem{definition}[theorem]{Definition}

\theoremstyle{remark}

\title{LoopPrune: Evolutionary Module Selection with Iterative Execution for Efficient Large Language Model Compression}

\author{%
  Shang Wang \\ 
  Independent Researcher\\
  \texttt{email.shangwang@gmail.com} \\
}

\begin{document}

\maketitle

\begin{abstract}
Structured pruning offers hardware-agnostic acceleration for Large Language Models (LLMs) but typically degrades performance by strictly adhering to the original static sequential execution graph. In this paper, we challenge this rigidity with \textbf{LoopPrune}, an evolutionary framework that transforms model compression into an \textbf{architectural re-discovery} process. By treating pre-trained layers as a library of reusable primitives, LoopPrune optimizes a dynamic execution path where modules can be skipped, executed once, or iterated via controlled loops. This approach effectively \textbf{decouples effective model depth from parameter count}, allowing compressed models to maintain high reasoning capacity. To navigate the vast combinatorial search space, we introduce a hybrid evolutionary strategy enhanced by a \textbf{Multi-Tier Population Initialization} mechanism, which stratifies the search start-point using cross-model elite transfer, structural priors, and Wanda score importance estimation. Extensive experiments on diverse LLM families demonstrate that LoopPrune sets a new state-of-the-art across all sparsity levels. Notably, LoopPrune identifies efficient iterative patterns that allow compressed models to \textbf{match or even surpass the zero-shot reasoning accuracy of their dense counterparts} on specific benchmarks, while maintaining near-lossless perplexity at high retention rates. Code is available at \url{https://github.com/ra225/LoopPrune}.
\end{abstract}

\section{Introduction}
\label{sec:intro}

Large Language Models (LLMs) excel in natural language tasks, but their unprecedented scale poses significant challenges for deployment on resource-constrained hardware \citep{brown2020language, touvron2023llama}. Consequently, model compression---particularly pruning---has emerged as a critical field of study to alleviate prohibitive computational costs.

Existing pruning paradigms typically fall into two categories: unstructured pruning \citep{frantar2023sparsegpt, sun2024a} and structured pruning \citep{Fan2020Reducing, ashkboos2024slicegpt}. Despite their successes, these methods share a fundamental limitation: they treat neural architectures as \textit{static execution graphs}. In this paradigm, each selected module is executed exactly once sequentially. This rigid one-to-one mapping between memory presence and execution frequency creates a severe bottleneck.

We challenge this rigidity with \textbf{LoopPrune}, rooted in \textbf{Depth-Parameter Decoupling}. Structured pruning suffers from coupled degradation: removing a layer deletes both stored knowledge (parameters) and a non-linear reasoning step (depth). Traditional methods treat this coupling as an absolute physical constraint, causing unavoidable performance collapse at low retention rates. LoopPrune overcomes this by transforming compression into \textbf{architectural re-discovery}.

By selectively applying iterative execution (loops) to high-utility pre-trained primitives, we compensate for lost reasoning depth without introducing new parameters. This effectively decouples the model's effective inference depth from its physical memory footprint. Crucially, LoopPrune discovers non-sequential execution paths directly on off-the-shelf dense models to maximize parameter efficiency.

To navigate this expanded search space, LoopPrune employs an Evolutionary Algorithm (EA) enhanced by a \textbf{Multi-Tier Population Initialization} strategy. Our empirical evaluation on diverse LLM families (LLaMA2, LLaMA3.1, Qwen2.5, Qwen3, Qwen3.5) demonstrates that LoopPrune sets a new state-of-the-art across all sparsity levels. On downstream tasks like ARC-e, OBQA, and WinoGrande, our configurations even \textbf{surpass the original dense model}.

\begin{figure}[t]
\vspace{-5mm}
\centering
\includegraphics[width=\textwidth]{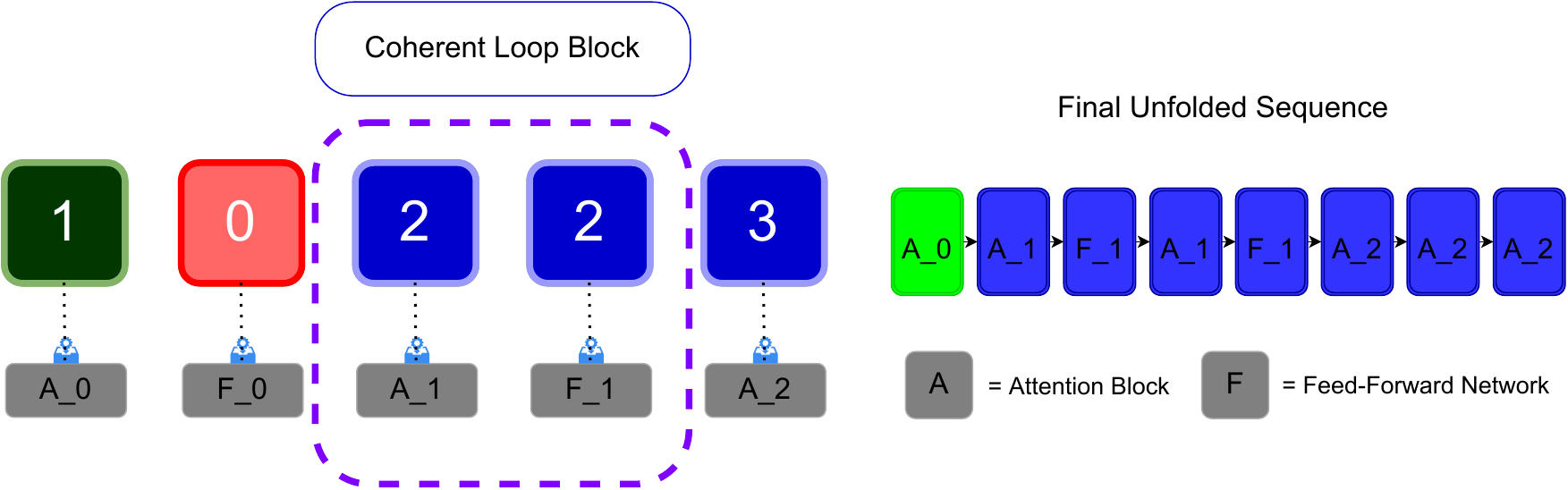}
\caption{Schematic diagram of the chromosome decoding mechanism in LoopPrune. The figure illustrates the complete mapping from a discrete gene sequence (e.g., $c=[1, 0, 2, 2, 3]$) to a dynamic execution path. Pre-trained modules (Attention block $A$ and FFN block $F$) are treated as reusable primitives. Gene values dictate the execution mode: $0$ for pruning/skipping, $1$ for standard single execution, and $\ge 2$ for looped iterations. Notably, adjacent genes with identical values $\ge 2$ are grouped into a ``Coherent Loop Block'' (e.g., the $[A_1, F_1]$ block repeated twice). This unfolding process demonstrates how LoopPrune decouples effective model depth from the physical parameter count.}
\label{fig:framework}
\vspace{-4mm}
\end{figure}

\textbf{Our core contributions are summarized as follows:}
\begin{itemize}
    \item \textbf{Loop-based Execution Paradigm}: We redefine LLM pruning as execution path optimization, enabling modules to be skipped, executed once, or iterated.
    \item \textbf{Superior Reasoning Efficiency}: Iterative execution enables LoopPrune to achieve state-of-the-art perplexity and frequently \textbf{outperform dense models on zero-shot benchmarks}.
    \item \textbf{Decoupled Depth-Width Search}: Loop multiplicities discover architectures where effective depth is preserved or enhanced under parameter constraints.
    \item \textbf{Hybrid Optimization}: A stratified initialization strategy and hybrid search (GA + Local Search) yields substantial improvements over vanilla evolutionary methods.
\end{itemize}

\section{Related Work}
\label{sec:related}

\textbf{Structured Pruning.}
Model pruning includes unstructured and structured approaches. Unstructured methods like Magnitude \citep{han2015learning}, SparseGPT \citep{frantar2023sparsegpt}, and Wanda \citep{sun2024a} achieve high sparsity by removing individual weights, but produce irregular matrices requiring specialized hardware for acceleration. Conversely, structured pruning removes coarse-grained blocks (e.g., attention heads or rows/columns), offering hardware-agnostic speedups. Among structured methods, LLM-Pruner \citep{ma2023llm} uses dependency graphs, SliceGPT \citep{ashkboos2024slicegpt} employs matrix decomposition, ShortGPT \citep{men2025shortgpt} removes layers with low Block Influence, and RPGE \citep{li2025computation} estimates gradients from outdated sub-models via reweighting. Recently, RoPT \citep{lu2026reassessing} demonstrated that directly pruning final layers followed by partial-layer fine-tuning yields strong performance and accelerates training recovery. Despite these advances, most structured methods treat models as static sequences, causing unavoidable degradation at high compression ratios.

\textbf{Neural Architecture Search (NAS).}
NAS aims to automate the discovery of optimal network topologies \citep{real2019regularized, liu2018hierarchical}. To mitigate the prohibitive computational cost of training individual candidates, supernet-based NAS (or One-Shot NAS) methods \citep{pham2018efficient, Cai2020Once-for-All:, guo2020single, wang2025elastic} propose training a single over-parameterized ``supernet'' where all candidate sub-networks share weights.
In the context of post-training compression, a pre-trained Large Language Model can be naturally viewed as a high-quality supernet. Rather than training a supernet from scratch, compression becomes a process of efficiently sampling sub-structures directly from the pre-trained weights.
Evolutionary algorithms have proven effective for this discrete optimization problem \citep{javaheripi2022litetransformersearch, wang2023transformer, wang2023neural, wang2025w}. Our work extends this supernet philosophy by expanding the search space beyond simple module selection to include dynamic execution paths, effectively treating the dense layers as a library of reusable primitives.

\section{Method}
\label{sec:method}

\subsection{Problem Formulation and Rationale}
To operationalize the motivation of Depth-Parameter Decoupling, we formulate the compression process as a constrained execution path optimization problem. The core analytical challenge is that the introduction of loop multiplicities transforms the search space from a simple binary selection (retained vs. pruned) into an exponentially large, non-differentiable, and highly non-convex discrete landscape. Standard gradient-based architecture search or magnitude-based scoring, which assume monotonic performance degradation, are fundamentally inadequate here because they cannot evaluate the \textit{synergistic effect} of repeatedly executing coherent functional blocks.

Consider a transformer-based Large Language Model (LLM) with $L$ layers, where each layer $\ell$ consists of an attention module $A_\ell$ and a feed-forward network $F_\ell$. We denote the sequence of all pre-trained modules as $\mathcal{M} = [A_0, F_0, A_1, F_1, \ldots, A_{L-1}, F_{L-1}]$, resulting in a total of $2L$ candidate primitives.

Standard structured pruning treats optimization as a binary selection problem: \textit{which modules to retain?} We generalize this formulation by asking: \textit{which modules to keep, and with what repetition multiplicity?} This yields an execution path $\pi = [m_1, m_2, \ldots, m_T]$, where any module from $\mathcal{M}$ may appear zero times (pruned), once (standard execution), or multiple times (iterative looping).

Our objective is to identify an optimal execution path $\pi^*$ that minimizes calibration loss while adhering to a strict parameter budget. Crucially, the parameter cost is calculated based on the number of \textit{unique} modules retained in memory, not the total number of execution steps $T$. Formally, the optimization problem is:
\begin{equation}\pi^* = \argmin_{\pi \in \Pi} \mathcal{L}_{\text{calib}}(\pi) \quad \text{s.t.} \quad \frac{|\theta_\pi|}{|\theta_{\text{full}}|} \leq \eta_{\text{target}}\end{equation}
where $\Pi$ represents the space of valid execution paths that respect the topological ordering of the original computational graph, $\mathcal{L}_{\text{calib}}$ is the language modeling loss on a calibration set, $|\theta_\pi|$ denotes the count of unique parameters required to support path $\pi$, and $\eta_{\text{target}}$ is the target retention ratio.

\subsection{Loop-Based Chromosome Encoding}
To explore this combinatorial search space efficiently, we introduce a loop-based chromosome encoding $\mathbf{c} \in \{0, 1, \ldots, K\}^{2L}$, where $K$ represents the maximum allowable loop multiplicity. Each gene $c_i$ determines the execution mode of the $i$-th module in $\mathcal{M}$:

\begin{itemize}
    \item $c_i = 0$: Prune. The module is removed from memory and execution.
    \item $c_i = 1$: Standard. The module is executed exactly once.
    \item $c_i = k$ ($k \geq 2$): Loop Anchor. The module participates in a loop block of multiplicity $k$.
\end{itemize}

The decoding process, detailed in Algorithm~\ref{alg:decode}, translates this chromosome into an execution path. A schematic diagram of this decoding mechanism is shown in Figure~\ref{fig:framework}. A key feature of our decoding logic is the handling of consecutive loop genes: adjacent genes with identical values strictly greater than one are aggregated into a single coherent loop block that is iterated as a unit. This allows the search to discover both fine-grained module repetitions and coarse-grained layer-block repetitions.

This encoding provides a decoupled search space: \textit{effective depth} (total operations) is controlled by the sum of gene values, while \textit{model size} (memory footprint) is controlled by the count of non-zero genes. To ground this block-level design, Appendix~\ref{sec:theory} provides a residual dynamical-systems analysis deriving an approximation error bound for coherent block looping and a formal criterion characterizing when iterative execution outperforms module skipping.

\subsection{Evolutionary Search Framework: Bridging Algorithm and LLM Architecture}
Given that the search space size scales exponentially as $\mathcal{O}(K^{2L})$, rendering brute-force or differentiable methods intractable, we design a specialized Genetic Algorithm. Crucially, our algorithmic components are not ad-hoc heuristics; rather, they are rigorously derived from the intrinsic structural properties of transformer networks.

\subsubsection{Multi-Tier Population Initialization}
Because the performance landscape of loop-enabled architectures is highly sensitive, purely random initialization frequently collapses into degenerate execution paths. To navigate this, we initialize the population $\mathcal{P}$ using a stratified strategy that acts as a strong structural prior:

\textbf{1. Elite Pool Transfer.} We exploit the observation that optimal execution motifs are strongly tied to the internal weight distributions of specific LLM families. By transferring high-performing paths from prior searches, adjusted for the target parameter retention rate, we bypass the barren plateaus of the search space.

\textbf{2. Structural Priors.} We seed a portion of the population with patterns known to be effective in sparse LLMs, such as U-shaped retention and heavily parameterized feed-forward configurations.

\textbf{3. Wanda Score-Weighted Sampling.} Leveraging the pruning metric from \citet{sun2024a}, we estimate the sensitivity of each module via the product of weight magnitudes and input feature norms. We aggregate these element-wise scores to derive a module-level importance proxy. Genes are then initialized with probabilities proportional to their normalized scores, prioritizing structures with higher sensitivity.

\textbf{4. Constrained Random.} The remaining individuals are initialized randomly, subject to the constraint that the input embeddings and final classification head are always preserved.

\subsubsection{Fitness Evaluation}
The fitness function $f(\mathbf{c})$ is defined as the perplexity of the decoded model on a calibration dataset $\mathcal{D}_{\text{cal}}$:
\begin{equation}f(\mathbf{c}) = \exp\left(-\frac{1}{N} \sum_{x \in \mathcal{D}_{\text{cal}}} \log p_{\pi(\mathbf{c})}(x)\right)\end{equation}
where $N$ denotes the total number of tokens across all samples in $\mathcal{D}_{\text{cal}}$. To enforce the parameter budget, we apply a hard constraint during the generation of offspring. If a child chromosome exceeds $\eta_{\text{target}}$, we iteratively prune the gene with the lowest Wanda score until the budget is satisfied.

\subsubsection{Genetic Operations}
We evolve the population using a specific set of operators tailored for execution path discovery. Instead of treating genes as isolated variables, our operators respect the block-wise semantic processing nature of LLMs:

\textbf{Selection \& Crossover.} We utilize an elite truncation selection and multi-point crossover. By exchanging coherent segments of execution paths rather than individual genes, we preserve functional sub-structures that act jointly to process specific semantic phases.

\textbf{Mutation Strategies.} To balance exploration and exploitation while respecting the model's topology, our framework builds upon a baseline genetic algorithm by integrating specialized mutation operators:
\begin{enumerate}
    \item \textbf{Gradual Mutation:} Serving as the foundational exploration mechanism, this operator alters a single gene to an adjacent value. This reflects the hypothesis that local continuity exists in the performance landscape of loop multiplicities, enabling smooth baseline search.
    \item \textbf{Block-Aware Mutation:} Transformers process information through multi-layer functional blocks, meaning that mutating isolated genes can sometimes disrupt phase continuity. To mitigate this, this operator mutates a contiguous span of genes simultaneously to the same value, facilitating the discovery and preservation of deep iterative blocks as holistic units.
    \item \textbf{Performance-Aware Mutation:} To optimize search efficiency and prevent premature convergence, this operator dynamically scales the mutation rate based on an individual's relative fitness. It protects high-performing structures from destructive topological changes while aggressively mutating low-performing candidates to escape local minima.
\end{enumerate}

\subsection{Hybrid Optimization via Local Search}
While genetic algorithms are effective at global exploration, they lack sample efficiency for fine-grained refinement. We augment the evolutionary process with a periodic local search phase. At fixed intervals during evolution, we select the best-performing individual and apply a hill-climbing procedure. For each gene position, we evaluate the fitness impact of incrementing or decrementing the execution count. Updates that improve fitness without violating the parameter constraint are accepted immediately. This hybrid approach significantly accelerates convergence by fine-tuning the loop multiplicities of promising topologies.

\subsection{Lightweight Normalization Recalibration}
A pruned and looped execution path inherently exposes the pre-trained modules to activation statistics that deviate from the original dense model. In a standard dense architecture, the residual stream accumulates representations sequentially layer by layer. Crucially, modifying the execution path via skipping or looping primarily alters the magnitude and variance of this accumulated signal rather than fundamentally rotating the underlying semantic feature space, given that the core semantic extractors remain intact. Consequently, while standard affine projection weights exhibit strong robustness to these distributional shifts, normalization layers are disproportionately sensitive because their explicit architectural role is to govern these exact variances.

Therefore, rather than resorting to computationally expensive LoRA \citep{hu2022lora} or full fine-tuning, we introduce \textbf{Normalization Recalibration}. Specifically, we freeze all heavy attention and feed-forward parameters, optimizing exclusively the learnable scaling parameters $\gamma$ of the RMSNorm layers present in the discovered execution path (for architectures employing LayerNorm, the shift parameters $\beta$ can likewise be included):
\begin{equation}
\min_{\gamma} \sum_{x \in \mathcal{D}_{\text{tune}}} \mathcal{L}_{\text{NLL}}(x; \pi^*, \theta_{\text{frozen}}, \gamma)
\end{equation}
This targeted step effectively realigns the feature distributions across the re-ordered modules by directly correcting the amplitude deviations caused by the altered residual accumulations. As rigorously verified in our experiments (Section \ref{sec:exp_rmsnorm}), this approach successfully bridges the distribution shift with a minimal parameter footprint and negligible computational overhead.

\section{Experiments}
\label{sec:exp}

\subsection{Experimental Setup}
\textbf{Search Hyperparameters.}
Our evolutionary search uses a population size of 100 over 100 generations, utilizing top-20 selection and two-point crossover with $p_c=1.0$. The base mutation rate is set to $p_m=0.05$. Initialization employs 60\% elite transfer, 15\% structural priors, 20\% Wanda-guided, and 5\% random. Local Search triggers every 10 generations. Further details are provided in Appendix~\ref{sec:impl_details}.

\textbf{Datasets and Metrics.} Following SliceGPT~\citep{ashkboos2024slicegpt}, we use WikiText-2~\citep{merity2017pointer} for language modeling evaluation. Specifically, we calculate fitness using 15 calibration samples and perform RMSNorm recalibration on 1,024 non-overlapping windows of length 1,024 from the training split. Final perplexity is reported on the full test set with a sequence length of 2,048. For downstream evaluation, we measure zero-shot accuracy across seven standard reasoning benchmarks: ARC-Challenge, ARC-Easy~\citep{clark2018think}, WinoGrande~\citep{sakaguchi2021winogrande}, HellaSwag~\citep{zellers2019hellaswag}, OpenBookQA~\citep{mihaylov2018can}, PIQA~\citep{bisk2020piqa}, and BoolQ~\citep{clark2019boolq}.

\textbf{Baselines and Protocol Fairness.} We use five state-of-the-art structured pruning methods—LLM-Pruner~\citep{ma2023llm}, SliceGPT~\citep{ashkboos2024slicegpt}, ShortGPT~\citep{men2025shortgpt}, RPGE (Reweighted Policy Gradient Estimator)~\citep{li2025computation}, and RoPT (Reverse-order Pruning and Partial-layer Tuning)~\citep{lu2026reassessing}—as baselines. All results are obtained by running their official implementations under their standard recovery recipes (note that ShortGPT is training-free, whereas LLM-Pruner, SliceGPT, RPGE, RoPT, and LoopPrune incorporate post-pruning recovery). Main tables compare all methods under identical unique-parameter retention budgets; because looped execution introduces additional compute steps relative to static pruning, we explicitly isolate iso-FLOP and iso-latency comparisons (our \textit{Skip-Only} variant) in Appendix~\ref{sec:param_compute_tradeoff} and Table~\ref{tab:efficiency_full}.

\textbf{Search cost.}
Experiments run on NVIDIA A100 80GB GPUs. For LLaMA2-7B, search takes 2.7 GPU hours and fine-tuning an additional 0.5 GPU hours.

\begin{table}[t]
\vspace{-8mm}
\centering
\caption{Performance comparison of LoopPrune against state-of-the-art baselines across diverse LLM architectures at various parameter retention ratios. We report WikiText-2 perplexity (PPL$\downarrow$) with sequence length 2048. Bold indicates the best performance at each ratio. All methods are evaluated under the same test setting and unique-parameter retention budget.}
\label{tab:main_ppl_results}
\small
\setlength{\tabcolsep}{5pt}
\begin{tabular}{clccccccc}
\toprule
\multirow{2}{*}{\makecell{Retention \\ (\%)}} & \multirow{2}{*}{Method} & \multicolumn{2}{c}{LLaMA2} & \multicolumn{2}{c}{Qwen2.5} & LLaMA3.1 & Qwen3 & Qwen3.5 \\
\cmidrule(lr){3-4} \cmidrule(lr){5-6} \cmidrule(lr){7-7} \cmidrule(lr){8-8} \cmidrule(lr){9-9}
& & 7B & 13B & 7B & 14B & 8B & 8B & 9B \\
\midrule
100 & Dense & 5.50 & 4.90 & 6.86 & 5.32 & 6.22 & 9.71 & 8.62 \\
\midrule
\multirow{6}{*}{90} 
& LLM-Pruner & 8.87 & 8.52 & 9.76 & 9.94 & 9.54 & 14.21 & 11.83 \\
& ShortGPT & 8.15 & 6.82 & 9.68 & 9.15 & 7.95 & 13.24 & 10.11 \\
& SliceGPT & 7.41 & 7.31 & 9.29 & 8.68 & 8.42 & 12.56 & 10.51 \\
& RPGE & 6.99 & 6.67 & 8.67 & 8.37 & 8.12 & 11.95 & 10.12 \\
& RoPT & 6.84 & 6.45 & 8.42 & 7.54 & 7.61 & 11.83 & 9.97 \\
& LoopPrune (ours) & \textbf{5.62} & \textbf{5.01} & \textbf{7.64} & \textbf{6.15} & \textbf{6.83} & \textbf{10.64} & \textbf{9.25} \\
\midrule
\multirow{6}{*}{80} 
& LLM-Pruner & 10.83 & 9.56 & 15.82 & 14.25 & 12.87 & 18.54 & 15.92 \\
& ShortGPT & 10.22 & 7.94 & 14.52 & 12.64 & 10.14 & 17.51 & 12.86 \\
& SliceGPT & 9.29 & 8.31 & 13.77 & 11.38 & 11.23 & 16.42 & 14.15 \\
& RPGE & 8.27 & 7.44 & 10.45 & 9.87 & 10.55 & 14.22 & 12.45 \\
& RoPT & 8.56 & 7.82 & 11.53 & 9.91 & 9.54 & 14.36 & 12.63 \\
& LoopPrune (ours) & \textbf{6.71} & \textbf{5.64} & \textbf{8.71} & \textbf{7.11} & \textbf{7.39} & \textbf{12.19} & \textbf{10.02} \\
\midrule
\multirow{6}{*}{70} 
& LLM-Pruner & 17.03 & 15.98 & 39.32 & 29.17 & 20.15 & 38.62 & 28.45 \\
& ShortGPT & 14.85 & 10.15 & 28.41 & 18.47 & 13.48 & 30.15 & 16.53 \\
& SliceGPT & 12.73 & 11.67 & 25.66 & 16.25 & 15.31 & 27.81 & 19.34 \\
& RPGE & 16.41 & 12.35 & 34.97 & 32.51 & 22.45 & 45.67 & 38.74 \\
& RoPT & 14.23 & 12.91 & 27.84 & 17.65 & 17.26 & 29.54 & 21.45 \\
& LoopPrune (ours) & \textbf{8.25} & \textbf{6.59} & \textbf{11.12} & \textbf{9.60} & \textbf{9.64} & \textbf{15.44} & \textbf{12.43} \\
\midrule
\multirow{6}{*}{50} 
& LLM-Pruner & 39.78 & 26.31 & 69.10 & 56.41 & 45.32 & 72.19 & 52.47 \\
& ShortGPT & 36.19 & 19.46 & 58.17 & 36.92 & 30.65 & 59.88 & 32.47 \\
& SliceGPT & 31.61 & 18.11 & 53.29 & 32.67 & 35.18 & 55.43 & 37.82 \\
& RPGE & 48.59 & 29.39 & 104.70 & 79.75 & 62.14 & 115.38 & 85.91 \\
& RoPT & 35.18 & 21.05 & 56.72 & 35.21 & 38.45 & 61.27 & 41.56 \\
& LoopPrune (ours) & \textbf{13.84} & \textbf{10.03} & \textbf{25.04} & \textbf{16.94} & \textbf{22.98} & \textbf{32.06} & \textbf{23.24} \\
\bottomrule
\end{tabular}
\vspace{-4mm}
\end{table}

\subsection{Main Results}

\Cref{tab:main_ppl_results} reports the WikiText-2 perplexity of LoopPrune and baselines across diverse LLM families (LLaMA2/3.1, Qwen2.5/3/3.5) under 50\%--90\% parameter retention. The experimental results demonstrate that LoopPrune consistently maintains a leading position across all settings, effectively breaking the bottlenecks of traditional pruning through architectural re-discovery.

First, LoopPrune achieves near-lossless performance across various architectures under moderate compression. Notably, on LLaMA2-13B at 90\% retention, it achieves a perplexity of 5.01, closely tracking the original dense model (4.90) and substantially outperforming the strongest baseline, RoPT (6.45). 

Second, the advantages of our approach become particularly pronounced under extreme compression at 50\% parameter retention. Traditional static pruning methods suffer from catastrophic performance degradation at this level due to the severe loss of non-linear reasoning depth. For instance, on Qwen3.5-9B, methods like RPGE deteriorate drastically to a perplexity of 85.91, while ShortGPT (32.47) and SliceGPT (37.82) also exhibit significant performance collapse. In stark contrast, LoopPrune successfully compensates for this lost depth via iterative execution, maintaining a highly competitive perplexity of 23.24. 

Finally, LoopPrune significantly improves parameter efficiency, successfully shifting the Pareto frontier of model compression. For example, Qwen3-8B at only 70\% retention (15.44) surpasses the performance of SliceGPT operating at a much higher 80\% retention rate (16.42). This decoupling of effective depth from parameter count enables the compressed models to maintain formidable language modeling capabilities even under severe resource constraints.

\subsection{Downstream Zero-Shot Reasoning}
\label{sec:zero_shot_main}

To evaluate how effectively LoopPrune preserves complex reasoning capabilities beyond language modeling perplexity, \Cref{tab:main_zeroshot} presents the zero-shot accuracy of Qwen2.5-14B and Qwen3.5-9B across seven standard benchmarks under 70\%--90\% parameter retention (extended evaluations on the remaining model families, extreme 50\% compression, and generative coding/math benchmarks are provided in Appendix~\ref{sec:zero_shot}).

\begin{table}[t]
\vspace{-4mm}
\centering
\caption{Zero-shot accuracy evaluation on Qwen2.5-14B and Qwen3.5-9B across multiple sparsity levels (70\%--90\% retention). Bold indicates the best performance at each ratio. Underlined values indicate where LoopPrune surpasses the original dense model.}
\label{tab:main_zeroshot}
\small
\setlength{\tabcolsep}{4pt} 
\resizebox{\textwidth}{!}{%
\begin{tabular}{clccccccccc}
\toprule
\multirow{2}{*}{Model} & \multirow{2}{*}{Method} & \multirow{2}{*}{\makecell{Ratio (\%)}} & \multicolumn{8}{c}{Zero-shot Accuracy $\uparrow$} \\
\cmidrule(lr){4-11}
& & & ARC-c & ARC-e & Wino & Hella & OBQA & PIQA & BoolQ  &  Avg \\
\midrule
\multirow{10}{*}{\makecell{Qwen2.5\\-14B}}
& Dense & 100 & 58.87 & 79.17 & 75.37 & 82.90 & 45.00 & 82.10 & 85.23 & 72.66 \\
\cmidrule(lr){2-11}
& RPGE & 90 & 49.40 & 71.09 & 70.17 & 69.82 & 44.40 & 75.19 & 72.63 & 64.67 \\
& RoPT & 90 & 51.45 & 76.26 & 71.98 & 74.42 & 44.80 & 77.86 & 74.83 & 67.37 \\
& LoopPrune (ours) & 90 & \textbf{54.95} & \underline{\textbf{81.61}} & \textbf{74.11} & \textbf{78.68} & \underline{\textbf{45.20}} & \textbf{80.96} & \textbf{77.80} & \textbf{70.47} \\
\cmidrule(lr){2-11}
& RPGE & 80 & 48.72 & 69.70 & 69.53 & 63.81 & \textbf{44.60} & 75.24 & 71.07 & 63.24 \\
& RoPT & 80 & 50.85 & 74.37 & 70.96 & 70.45 & 44.00 & 76.99 & 73.43 & 65.86 \\
& LoopPrune (ours) & 80 & \textbf{54.01} & \underline{\textbf{79.29}} & \textbf{73.88} & \textbf{77.64} & 43.40 & \textbf{80.74} & \textbf{75.93} & \textbf{69.27} \\
\cmidrule(lr){2-11}
& RPGE & 70 & 33.36 & 42.59 & 57.06 & 61.17 & 31.20 & 59.19 & 58.41 & 49.00 \\
& RoPT & 70 & 42.41 & 58.67 & 64.72 & 65.78 & 36.20 & 68.82 & 65.35 & 57.42 \\
& LoopPrune (ours) & 70 & \textbf{52.56} & \textbf{75.04} & \textbf{73.32} & \textbf{76.15} & \textbf{42.40} & \textbf{80.25} & \textbf{73.33} & \textbf{67.58} \\
\midrule
\multirow{10}{*}{\makecell{Qwen3.5\\-9B}}
& Dense & 100 & 55.80 & 74.16 & 73.09 & 78.07 & 42.60 & 80.30 & 89.17 & 70.46 \\ 
\cmidrule(lr){2-11}
& RPGE & 90 & 48.63 & 65.82 & 66.30 & 69.45 & 37.40 & 73.61 & 82.57 & 63.40 \\
& RoPT & 90 & 52.39 & 71.46 & 70.88 & 74.22 & 40.80 & 77.80 & 86.36 & 67.70 \\
& LoopPrune (ours) & 90 & \textbf{54.61} & \textbf{73.86} & \underline{\textbf{74.19}} & \textbf{76.84} & \textbf{42.20} & \textbf{79.54} & \textbf{88.13} & \textbf{69.91} \\
\cmidrule(lr){2-11}
& RPGE & 80 & 43.17 & 59.43 & 60.14 & 62.15 & 34.20 & 68.44 & 76.15 & 57.67 \\
& RoPT & 80 & 49.57 & 67.59 & 66.46 & 69.84 & 38.60 & 74.54 & 82.45 & 64.15 \\
& LoopPrune (ours) & 80 & \textbf{52.39} & \textbf{70.96} & \textbf{69.69} & \textbf{73.42} & \textbf{40.80} & \textbf{77.15} & \textbf{85.44} & \textbf{67.12} \\
\cmidrule(lr){2-11}
& RPGE & 70 & 36.69 & 50.13 & 53.67 & 54.21 & 30.20 & 61.43 & 68.32 & 50.66 \\
& RoPT & 70 & 44.88 & 61.24 & 61.88 & 63.85 & 35.80 & 69.80 & 77.25 & 59.24 \\
& LoopPrune (ours) & 70 & \textbf{49.15} & \textbf{66.84} & \textbf{65.90} & \textbf{68.55} & \textbf{38.80} & \textbf{74.16} & \textbf{81.53} & \textbf{63.56} \\
\bottomrule
\end{tabular}%
}
\vspace{-3mm}
\end{table}

\textbf{Surpassing Dense Counterparts via Iterative Execution.} A remarkable finding in \Cref{tab:main_zeroshot} is that LoopPrune not only outperforms static pruning baselines across all configurations, but also identifies efficient iterative patterns that allow compressed models to \textit{surpass the accuracy of their uncompressed dense counterparts}. Specifically, on Qwen2.5-14B, LoopPrune exceeds the dense baseline on ARC-e at both 90\% retention (\underline{81.61\%} vs.\ 79.17\%) and 80\% retention (\underline{79.29\%} vs.\ 79.17\%), as well as on OBQA at 90\% retention (\underline{45.20\%} vs.\ 45.00\%). Similarly, on Qwen3.5-9B at 90\% retention, LoopPrune outperforms the dense model on WinoGrande (\underline{74.19\%} vs.\ 73.09\%) while maintaining near-lossless average accuracy (69.91\% vs.\ 70.46\%). This empirically validates our core hypothesis that static sequential execution is not strictly optimal, and selectively looping high-utility primitives can amplify reasoning capacity.

\textbf{Robustness as Compression Tightens.} As the parameter retention ratio decreases to 70\%, static pruning methods suffer steep accuracy drops due to the permanent removal of non-linear reasoning steps. In contrast, LoopPrune's Depth-Parameter Decoupling compensates for lost physical layers through looped execution, outperforming the strongest baseline (RoPT) in average zero-shot accuracy by \textbf{+10.16\%} on Qwen2.5-14B and \textbf{+4.32\%} on Qwen3.5-9B at 70\% retention.

\begin{table}[t]
\vspace{-5mm}
\centering
\caption{Fine-tuning comparison on LLaMA2-13B. LoopPrune uses RMSNorm-only fine-tuning, while SliceGPT uses its official default LoRA configuration ($r=32$, $\alpha=10$). Our approach achieves better improvements with 100$\times$ fewer trainable parameters and up to 5.5$\times$ faster training.}
\label{tab:finetuning_comparison}
\small 
\setlength{\tabcolsep}{5.5pt} 
\begin{tabular}{lccccccc}
\toprule
\multirow{2}{*}{Retention} & \multirow{2}{*}{Method} & \multicolumn{2}{c}{Perplexity} & \multirow{2}{*}{Improvement} & \multicolumn{2}{c}{Trainable Params} & \multirow{2}{*}{Time} \\
\cmidrule(lr){3-4} \cmidrule(lr){6-7}
& & Before & After & & Count & \% of Total & \\
\midrule
\multirow{2}{*}{90\%}
& LoopPrune & 5.80 & \textbf{5.01} & \textbf{13.6\%} & 363K & 0.0031\% & 0.6h \\
& SliceGPT & 8.27 & 7.31 & 11.6\% & 120.6M & 0.89\% & 3.3h \\
\cmidrule(lr){1-8}
\multirow{2}{*}{80\%}
& LoopPrune & 6.76 & \textbf{5.64} & \textbf{16.6\%} & 317K & 0.0031\% & 0.6h \\
& SliceGPT & 9.28 & 8.31 & 10.5\% & 116.0M & 0.97\% & 3.1h \\
\cmidrule(lr){1-8}
\multirow{2}{*}{70\%}
& LoopPrune & 8.27 & \textbf{6.59} & \textbf{20.3\%} & 282K & 0.0031\% & 0.6h \\
& SliceGPT & 14.51 & 11.67 & 19.6\% & 111.5M & 1.08\% & 2.9h \\
\cmidrule(lr){1-8}
\multirow{2}{*}{50\%}
& LoopPrune & 17.27 & \textbf{10.03} & \textbf{41.9\%} & 200K & 0.0031\% & 0.6h \\
& SliceGPT & 23.21 & 18.11 & 22.0\% & 102.3M & 1.41\% & 2.7h \\
\bottomrule
\end{tabular}
\end{table}

\subsection{Effectiveness of RMSNorm Fine-tuning}
\label{sec:exp_rmsnorm}

\begin{figure}[t]
\centering
\includegraphics[width=0.92\textwidth]{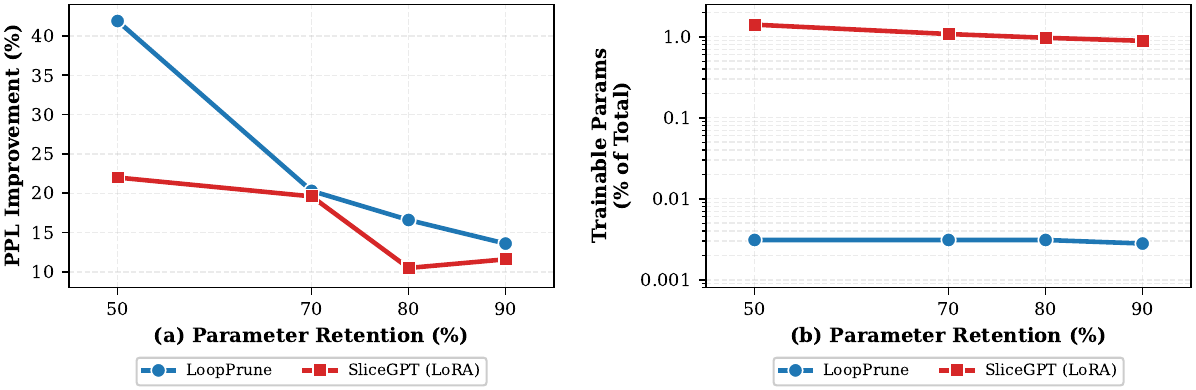}
\caption{Fine-tuning efficiency on LLaMA2-13B: \textbf{(a)} perplexity improvement and \textbf{(b)} trainable parameter share (log scale). LoopPrune delivers larger gains at a constant $\sim$0.003\% trainable ratio, whereas LoRA requires 100--600$\times$ more parameters and scales poorly with compression.}
\label{fig:finetuning_efficiency}
\vspace{-4mm}
\end{figure}

To verify that RMSNorm-only fine-tuning suffices to bridge execution-induced distribution shifts, we compare it against SliceGPT's default LoRA fine-tuning ($r=32$, $\alpha=10$) on LLaMA2-13B (Table~\ref{tab:finetuning_comparison} and Figure~\ref{fig:finetuning_efficiency}).

\textbf{Key observations:} (1) LoopPrune consistently achieves larger perplexity improvements, especially at high compression (41.9\% vs.\ 22.0\% at 50\% retention). (2) RMSNorm recalibration trains 100--600$\times$ fewer parameters than LoRA (200K--363K vs.\ 102M--121M) and runs 4.5--5.5$\times$ faster (0.6h vs.\ 2.7--3.3h). (3) Its trainable parameter share remains constant at $\sim$0.003\% across all sparsity levels, whereas LoRA's increases from 0.89\% to 1.41\%, confirming that lightweight normalization recalibration suffices and scales cleanly to aggressive pruning.

Figure~\ref{fig:finetuning_efficiency} visualizes the efficiency advantage: LoopPrune achieves better improvements with orders of magnitude fewer trainable parameters. The gap widens at higher compression ratios, where LoRA requires increasingly more parameters relative to model size while our method maintains constant efficiency.

This empirical evidence rigorously validates our hypothesis that RMSNorm recalibration is not only theoretically justified but empirically sufficient for adapting to dynamic execution paths, demonstrating a decisive efficiency advantage over general-purpose adaptation methods like LoRA.

\begin{table}[t]
\vspace{-5mm}
\centering
\setlength{\tabcolsep}{6pt}
\caption{Results of extra large language models. Perplexity (PPL$\downarrow$) is reported on WikiText2 where SliceGPT is calibrated at sequence length 1024.
Methods are evaluated under the same test setting.}
\label{tab:wiki2_ppl}

\resizebox{\textwidth}{!}{%
\begin{tabular}{lccccccccc}
\toprule
& \multicolumn{9}{c}{\textbf{Pruning Ratio (\%)}} \\
\cmidrule(lr){2-10}
\multirow{2}{*}{\textbf{Model}}
& \multirow{2}{*}{Dense}
& \multicolumn{2}{c}{10}
& \multicolumn{2}{c}{20}
& \multicolumn{2}{c}{30}
& \multicolumn{2}{c}{50} \\
\cmidrule(lr){3-4}\cmidrule(lr){5-6}\cmidrule(lr){7-8}\cmidrule(lr){9-10}
&
& SliceGPT & Ours
& SliceGPT & Ours
& SliceGPT & Ours
& SliceGPT & Ours \\
\midrule
Qwen3.5-27B
& 6.86
& 7.81 & \textbf{7.09}
& 8.89 & \textbf{7.42}
& 11.02 & \textbf{8.41}
& 22.91 & \textbf{15.43} \\
LLaMA2-70B
& 3.32
& 3.74 & \textbf{3.56}
& 4.63 & \textbf{4.19}
& 5.59 & \textbf{4.94}
& 9.32 & \textbf{7.40} \\
\bottomrule
\end{tabular}%
}
\vspace{-4mm}
\end{table}

\subsection{Experiments on Extra-Large Language Models}
\label{sec:xlm}
We further evaluate the scalability of LoopPrune on extra-large models (Qwen3.5-27B and LLaMA2-70B).

\subsubsection{Accuracy under Large-Scale Pruning}
\label{sec:xlm_acc}
Table~\ref{tab:wiki2_ppl} reports WikiText-2 perplexity results under different pruning ratios. LoopPrune consistently outperforms SliceGPT across all models and sparsity levels, with the gap becoming more pronounced at higher compression. 

A key factor behind this difference is parameter efficiency. SliceGPT relies on additional orthogonal rotation matrices to reshape the parameter space, which significantly increases the effective parameter count. As a result, even under the same nominal sparsity, SliceGPT retains substantially more parameters than LoopPrune, and at 10\% sparsity its total parameter count can even exceed that of the original dense model. In contrast, LoopPrune strictly enforces the parameter budget by counting only unique retained modules.

\begin{table}[t]
\centering
\small 
\setlength{\tabcolsep}{4.5pt} 
\caption{Inference efficiency on LLaMA2-70B following SliceGPT~\citep{ashkboos2024slicegpt} ($L_{\text{in}}=L_{\text{out}}=128$, BS=1, FP16) on a unified 4$\times$ A100-SXM4 80GB node (TP=4, NVLink; 5 warmup, 10 timed runs). \textbf{Eff.\ Depth}: executed modules vs.\ dense; \textbf{Mem}: aggregate peak VRAM; \textbf{E2E}: $T_{\text{prefill}}+T_{\text{decode}}$; \textbf{Tok/s}: $L_{\text{out}}/T_{\text{decode}}$; \textbf{Speedup}: $T_{\text{E2E}}^{\text{dense}}/T_{\text{E2E}}^{\text{pruned}}$. \textit{Skip-Only} isolates the depth--latency trade-off at 70\% and 50\% retention.}
\label{tab:efficiency_full}
\resizebox{\textwidth}{!}{%
\begin{tabular}{lcccccccc}
\toprule
\textbf{Method} & \textbf{Ratio(\%)} & \textbf{Params(B)} & \textbf{Params(\%)} & \textbf{Eff. Depth(\%)} & \textbf{Mem(GB)} & \textbf{E2E(ms)} & \textbf{Tok/s} & \textbf{Speedup} \\
\midrule
Dense             & 100 & 68.98 & 100.0 & 100.0 & 151.9 & 7316.8 & 17.92 & 1.00$\times$ \\
\cmidrule(lr){1-9}
SliceGPT          & 90  & 70.78 & 102.6 & --    & 160.2 & 7863.8 & 16.62 & 0.93$\times$ \\
Ours (Full)       & 90  & \textbf{61.98} & \textbf{89.9} & $\sim$97 & \textbf{137.9} & \textbf{7114.8} & \textbf{18.42} & \textbf{1.03}$\times$ \\
\cmidrule(lr){1-9}
SliceGPT          & 80  & 62.15 & 90.1  & --    & 139.6 & 7207.8 & 18.12 & 1.02$\times$ \\
Ours (Full)       & 80  & \textbf{55.08} & \textbf{79.9} & $\sim$93 & \textbf{123.5} & \textbf{6838.4} & \textbf{19.16} & \textbf{1.07}$\times$ \\
\cmidrule(lr){1-9}
SliceGPT          & 70  & 53.64 & 77.8  & --    & 122.7 & 6445.3 & 20.28 & 1.14$\times$ \\
Ours (Full)       & 70  & \textbf{48.19} & \textbf{69.9} & $\sim$90 & \textbf{108.8} & 6566.3 & 19.94 & 1.11$\times$ \\
\textit{Ours (Skip-Only)} & 70 & \textbf{48.19} & \textbf{69.9} & $\sim$70 & \textbf{108.8} & \textbf{5301.9} & \textbf{24.77} & \textbf{1.38}$\times$ \\
\cmidrule(lr){1-9}
SliceGPT          & 50  & 37.44 & 54.3  & --    & 85.2  & 5970.5 & 21.79 & 1.22$\times$ \\
Ours (Full)       & 50  & \textbf{34.35} & \textbf{49.8} & $\sim$78 & \textbf{77.5}  & 5827.4 & 22.51 & 1.26$\times$ \\
\textit{Ours (Skip-Only)} & 50 & \textbf{34.35} & \textbf{49.8} & $\sim$50 & \textbf{77.5}  & \textbf{3941.2} & \textbf{33.41} & \textbf{1.86}$\times$ \\
\bottomrule
\end{tabular}%
}
\vspace{-4mm}
\end{table}

\subsubsection{Inference Efficiency}
\label{sec:xlm_speed}

We evaluate real-world inference efficiency on LLaMA2-70B in Table~\ref{tab:efficiency_full} under a fixed 4$\times$ A100-80GB (TP=4) setup so that all sparsity levels---including the dense model and SliceGPT at 90\% retention---are compared on identical hardware topology. Because LoopPrune reinvests a portion of the compute saved by pruning into looped iterations (e.g., executing $\sim$78\% effective depth at 50\% unique parameter retention), its end-to-end speedup tracks the effective execution depth (modulated by fixed embedding, LM-head, and TP communication overhead) rather than raw parameter count. Even with this reinvested compute, \textit{Ours (Full)} achieves a \textbf{1.26$\times$} speedup over the dense baseline at 50\% retention---outperforming SliceGPT (1.22$\times$) while using 7.7~GB less aggregate peak memory and achieving substantially lower perplexity (7.40 vs.\ 9.32).

At moderate compression (70\% retention), \textit{Ours (Full)} achieves comparable latency to SliceGPT (1.11$\times$ vs.\ 1.14$\times$) while reducing aggregate peak VRAM by 13.9~GB and delivering stronger perplexity. Moreover, for latency-critical deployments where maximum throughput is prioritized over looped depth recovery, disabling loops (\textit{Ours (Skip-Only)}) directly translates unique parameter reduction into wall-clock acceleration, reaching \textbf{1.38$\times$} at 70\% retention and \textbf{1.86$\times$} at 50\% retention without SliceGPT's auxiliary rotation overhead (which causes a net 0.93$\times$ slowdown at 90\% retention). Extended evaluations on memory scaling, KV-cache behavior, and decoding throughput across larger batch sizes are provided in Appendix~\ref{sec:app_inference_scale}.

\subsection{Ablations}
\subsubsection{Elite Pool Transfer}
\begin{wrapfigure}{r}{0.35\textwidth} 
  \centering
  \includegraphics[width=\linewidth]{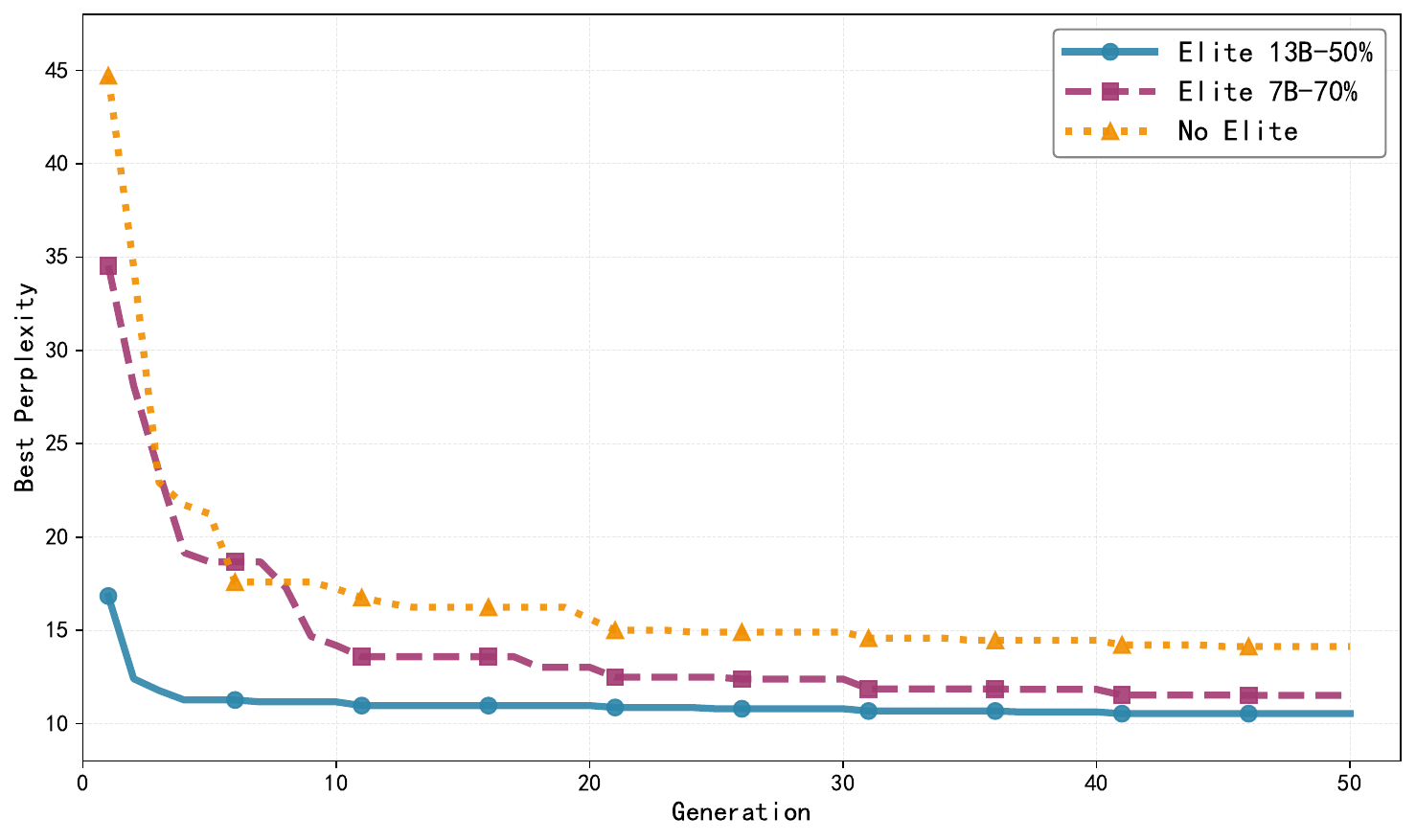}
  \caption{Convergence trajectories of the best-performing individuals on LLaMA2-13B at 70\% parameter retention using different elite initialization strategies.}
  \label{fig:convergence_curves}
  \vspace{-8mm}
\end{wrapfigure}
To validate the efficacy of our initialization strategy, we conducted an ablation study on LLaMA2-13B at a 70\% parameter retention ratio (population size 50, 50 generations). We compared a baseline of random initialization against two elite transfer sources: (1) \textit{Cross-Model Transfer} (from LLaMA2-7B at 70\% retention) and (2) \textit{Cross-Sparsity Transfer} (from LLaMA2-13B at 50\% retention). Figure~\ref{fig:convergence_curves} illustrates the convergence trajectories.

Based on these results, we derive two key insights regarding the search efficiency: (1) Superior Convergence and Performance: Initializing with historical elites significantly accelerates the search process. Both transfer strategies converge to near-optimal solutions within the first 20 generations, whereas random initialization struggles to escape local minima. This is reflected in the final perplexity scores, where elite transfer yields substantial gains over the random baseline.
(2) Intrinsic Structure Over Sparsity: Crucially, \textit{Cross-Sparsity Transfer} (same model, different ratio) outperforms \textit{Cross-Model Transfer} (different model, same ratio). This suggests that optimal execution paths are highly specific to the model family's internal weight distribution. Consequently, transferring structural knowledge from the same model---even at a different sparsity level---provides a higher-quality prior than matching the target sparsity using a different architecture.

\subsubsection{Advanced Mutation and Hybrid Optimization}

\begin{wraptable}{r}{0.5\textwidth}
\vspace{-2mm}
\centering
\caption{Ablation study of search components on LLaMA2-13B at 50\% parameter retention. Each row represents the cumulative addition of a specific operator to the baseline Genetic Algorithm.}
\label{tab:advanced_ablation}
\resizebox{\linewidth}{!}{%
\begin{tabular}{lcc}
\toprule
\textbf{Configuration} & \textbf{Final PPL} & \textbf{Gain} \\
\midrule
Baseline GA & 19.24 & - \\
+ Block-aware mutation & 18.73 & +2.7\% \\
+ Performance-aware mutation & 18.37 & +4.5\% \\
+ Local search (every 10 gen) & \textbf{17.27} & \textbf{+10.2\%} \\
\bottomrule
\end{tabular}%
}
\vspace{-2mm}
\end{wraptable}

To isolate the contributions of our proposed optimization mechanisms, we conducted an ablation study on LLaMA2-13B at 50\% parameter retention. Starting from a standard baseline Genetic Algorithm (GA) which exclusively utilizes the Gradual Mutation operator, we incrementally integrated our specialized mechanisms: Block-aware mutation, Performance-aware (Adaptive) mutation, and periodic Local Search.

As detailed in \Cref{tab:advanced_ablation}, each component yields a monotonic improvement in model fidelity. Most notably, the integration of Local Search delivers the most substantial gain (improving the baseline by 10.2\%). This suggests that while advanced mutation strategies aid in global exploration, the hybrid approach of coupling evolution with fine-grained local exploitation is critical for refining the precise loop multiplicities required for high-performance compression (further ablations in Appendix~\ref{sec:further_ablation}).

\section{Conclusion}
\label{sec:conclusion}

We introduced LoopPrune, which reframes structured pruning as dynamic execution path optimization over reusable pre-trained primitives, decoupling effective depth from parameter count. Across LLaMA (v2, v3.1) and Qwen (v2.5, v3, v3.5) families, LoopPrune consistently sets state-of-the-art performance across all sparsity levels---maintaining strong reasoning even at 50\% retention where static baselines collapse, and occasionally surpassing dense models on zero-shot benchmarks. Paired with lightweight RMSNorm recalibration, LoopPrune offers a practical paradigm for building compact, high-capability LLMs.

\bibliography{references}

@article{clark2018think,
  title={Think you have solved question answering? try arc, the ai2 reasoning challenge},
  author={Clark, Peter and Cowhey, Isaac and Etzioni, Oren and Khot, Tushar and Sabharwal, Ashish and Schoenick, Carissa and Tafjord, Oyvind},
  journal={arXiv preprint arXiv:1803.05457},
  year={2018}
}

@inproceedings{clark2019boolq,
  title={BoolQ: Exploring the Surprising Difficulty of Natural Yes/No Questions},
  author={Clark, Christopher and Lee, Kenton and Chang, Ming-Wei and Kwiatkowski, Tom and Collins, Michael and Toutanova, Kristina},
  booktitle={Proceedings of the 2019 Conference of the North American Chapter of the Association for Computational Linguistics: Human Language Technologies, Volume 1 (Long and Short Papers)},
  pages={2924--2936},
  year={2019}
}

@inproceedings{bisk2020piqa,
  title={Piqa: Reasoning about physical commonsense in natural language},
  author={Bisk, Yonatan and Zellers, Rowan and Gao, Jianfeng and Choi, Yejin and others},
  booktitle={Proceedings of the AAAI conference on artificial intelligence},
  volume={34},
  number={05},
  pages={7432--7439},
  year={2020}
}

@inproceedings{mihaylov2018can,
  title={Can a Suit of Armor Conduct Electricity? A New Dataset for Open Book Question Answering},
  author={Mihaylov, Todor and Clark, Peter and Khot, Tushar and Sabharwal, Ashish},
  booktitle={Proceedings of the 2018 Conference on Empirical Methods in Natural Language Processing},
  pages={2381--2391},
  year={2018}
}

@inproceedings{zellers2019hellaswag,
  title={HellaSwag: Can a Machine Really Finish Your Sentence?},
  author={Zellers, Rowan and Holtzman, Ari and Bisk, Yonatan and Farhadi, Ali and Choi, Yejin},
  booktitle={Proceedings of the 57th Annual Meeting of the Association for Computational Linguistics},
  pages={4791--4800},
  year={2019}
}

@article{sakaguchi2021winogrande,
  title={Winogrande: An adversarial winograd schema challenge at scale},
  author={Sakaguchi, Keisuke and Bras, Ronan Le and Bhagavatula, Chandra and Choi, Yejin},
  journal={Communications of the ACM},
  volume={64},
  number={9},
  pages={99--106},
  year={2021},
  publisher={ACM New York, NY, USA}
}

@inproceedings{merity2017pointer,
title={Pointer Sentinel Mixture Models},
author={Stephen Merity and Caiming Xiong and James Bradbury and Richard Socher},
booktitle={International Conference on Learning Representations},
year={2017},
url={https://openreview.net/forum?id=Byj72udxe}
}

@article{brown2020language,
  title={Language models are few-shot learners},
  author={Brown, Tom and Mann, Benjamin and Ryder, Nick and Subbiah, Melanie and Kaplan, Jared D and Dhariwal, Prafulla and Neelakantan, Arvind and Shyam, Pranav and Sastry, Girish and Askell, Amanda and others},
  journal={Advances in neural information processing systems},
  volume={33},
  pages={1877--1901},
  year={2020}
}

@inproceedings{
hu2022lora,
title={Lo{RA}: Low-Rank Adaptation of Large Language Models},
author={Edward J Hu and yelong shen and Phillip Wallis and Zeyuan Allen-Zhu and Yuanzhi Li and Shean Wang and Lu Wang and Weizhu Chen},
booktitle={International Conference on Learning Representations},
year={2022},
url={https://openreview.net/forum?id=nZeVKeeFYf9}
}

@article{touvron2023llama,
  title={Llama: Open and efficient foundation language models},
  author={Touvron, Hugo and Lavril, Thibaut and Izacard, Gautier and Martinet, Xavier and Lachaux, Marie-Anne and Lacroix, Timoth{\'e}e and Rozi{\`e}re, Baptiste and Goyal, Naman and Hambro, Eric and Azhar, Faisal and others},
  journal={arXiv preprint arXiv:2302.13971},
  year={2023}
}

@inproceedings{frantar2023sparsegpt,
  title={Sparsegpt: Massive language models can be accurately pruned in one-shot},
  author={Frantar, Elias and Alistarh, Dan},
  booktitle={International conference on machine learning},
  pages={10323--10337},
  year={2023},
  organization={PMLR}
}

@article{javaheripi2022litetransformersearch,
  title={Litetransformersearch: Training-free neural architecture search for efficient language models},
  author={Javaheripi, Mojan and de Rosa, Gustavo and Mukherjee, Subhabrata and Shah, Shital and Religa, Tomasz and Teodoro Mendes, Caio Cesar and Bubeck, Sebastien and Koushanfar, Farinaz and Dey, Debadeepta},
  journal={Advances in Neural Information Processing Systems},
  volume={35},
  pages={24254--24267},
  year={2022}
}

@inproceedings{liu2018hierarchical,
  title={Hierarchical Representations for Efficient Architecture Search},
  author={Liu, Hanxiao and Simonyan, Karen and Vinyals, Oriol and Fernando, Chrisantha and Kavukcuoglu, Koray},
  booktitle={International Conference on Learning Representations},
  year={2018}
}

@inproceedings{real2019regularized,
  title={Regularized evolution for image classifier architecture search},
  author={Real, Esteban and Aggarwal, Alok and Huang, Yanping and Le, Quoc V},
  booktitle={Proceedings of the aaai conference on artificial intelligence},
  volume={33},
  number={01},
  pages={4780--4789},
  year={2019}
}

@inproceedings{
sun2024a,
title={A Simple and Effective Pruning Approach for Large Language Models},
author={Mingjie Sun and Zhuang Liu and Anna Bair and J Zico Kolter},
booktitle={The Twelfth International Conference on Learning Representations},
year={2024},
url={https://openreview.net/forum?id=PxoFut3dWW}
}

@inproceedings{
Fan2020Reducing,
title={Reducing Transformer Depth on Demand with Structured Dropout},
author={Angela Fan and Edouard Grave and Armand Joulin},
booktitle={International Conference on Learning Representations},
year={2020},
url={https://openreview.net/forum?id=SylO2yStDr}
}

@article{han2015learning,
  title={Learning both weights and connections for efficient neural network},
  author={Han, Song and Pool, Jeff and Tran, John and Dally, William},
  journal={Advances in neural information processing systems},
  volume={28},
  year={2015}
}

@inproceedings{
ashkboos2024slicegpt,
title={Slice{GPT}: Compress Large Language Models by Deleting Rows and Columns},
author={Saleh Ashkboos and Maximilian L. Croci and Marcelo Gennari do Nascimento and Torsten Hoefler and James Hensman},
booktitle={The Twelfth International Conference on Learning Representations},
year={2024},
url={https://openreview.net/forum?id=vXxardq6db}
}

@inproceedings{
li2025computation,
title={Computation and Memory-Efficient Model Compression with  Gradient Reweighting},
author={Zhiwei Li and Yuesen Liao and Binrui Wu and Yuquan Zhou and Xupeng Shi and Dongsheng Jiang and Yin Li and WEIZHONG ZHANG},
booktitle={The Thirty-ninth Annual Conference on Neural Information Processing Systems},
year={2025},
url={https://openreview.net/forum?id=qILtlupwrR}
}

@article{ma2023llm,
  title={Llm-pruner: On the structural pruning of large language models},
  author={Ma, Xinyin and Fang, Gongfan and Wang, Xinchao},
  journal={Advances in neural information processing systems},
  volume={36},
  pages={21702--21720},
  year={2023}
}

@inproceedings{pham2018efficient,
  title={Efficient neural architecture search via parameters sharing},
  author={Pham, Hieu and Guan, Melody and Zoph, Barret and Le, Quoc and Dean, Jeff},
  booktitle={International conference on machine learning},
  pages={4095--4104},
  year={2018},
  organization={PMLR}
}

@inproceedings{
Cai2020Once-for-All:,
title={Once-for-All: Train One Network and Specialize it for Efficient Deployment},
author={Han Cai and Chuang Gan and Tianzhe Wang and Zhekai Zhang and Song Han},
booktitle={International Conference on Learning Representations},
year={2020},
url={https://openreview.net/forum?id=HylxE1HKwS}
}

@inproceedings{guo2020single,
  title={Single path one-shot neural architecture search with uniform sampling},
  author={Guo, Zichao and Zhang, Xiangyu and Mu, Haoyuan and Heng, Wen and Liu, Zechun and Wei, Yichen and Sun, Jian},
  booktitle={European conference on computer vision},
  pages={544--560},
  year={2020},
  organization={Springer}
}

@inproceedings{men2025shortgpt,
  title={Shortgpt: Layers in large language models are more redundant than you expect},
  author={Men, Xin and Xu, Mingyu and Zhang, Qingyu and Yuan, Qianhao and Wang, Bingning and Lin, Hongyu and Lu, Yaojie and Han, Xianpei and Chen, Weipeng},
  booktitle={Findings of the Association for Computational Linguistics: ACL 2025},
  pages={20192--20204},
  year={2025}
}

@inproceedings{
lu2026reassessing,
title={Reassessing Layer Pruning in {LLM}s: New Insights and Methods},
author={Yao Lu and Hao Cheng and Yujie Fang and Zeyu Wang and Jiaheng Wei and Dongwei Xu and Qi Xuan and Zhaowei Zhu},
booktitle={The Fourteenth International Conference on Learning Representations},
year={2026},
url={https://openreview.net/forum?id=04Tfwy3LLC}
}

@article{marcus1993building,
  title={Building a large annotated corpus of English: The Penn Treebank},
  author={Marcus, Mitch and Santorini, Beatrice and Marcinkiewicz, Mary Ann},
  journal={Computational linguistics},
  volume={19},
  number={2},
  pages={313--330},
  year={1993}
}

@inproceedings{wang2025elastic,
  title={Elastic architecture search for efficient language models},
  author={Wang, Shang},
  booktitle={2025 IEEE International Conference on Multimedia and Expo (ICME)},
  pages={1--6},
  year={2025},
  organization={IEEE}
}

@inproceedings{wang2023transformer,
  title={A transformer-based neural architecture search method},
  author={Wang, Shang and Tang, Huanrong and Ouyang, Jianquan},
  booktitle={Proceedings of the Companion Conference on Genetic and Evolutionary Computation},
  pages={691--694},
  year={2023}
}

@inproceedings{wang2023neural,
  title={A neural architecture search method using auxiliary evaluation metric based on ResNet architecture},
  author={Wang, Shang and Tang, Huanrong and Ouyang, Jianquan},
  booktitle={Proceedings of the Companion Conference on Genetic and Evolutionary Computation},
  pages={687--690},
  year={2023}
}

@inproceedings{wang2025w,
  title={W-PCA based gradient-free proxy for efficient search of lightweight language models},
  author={Wang, Shang},
  booktitle={International Conference on Learning Representations},
  volume={2025},
  pages={42419--42440},
  year={2025}
}
\bibliographystyle{plainnat}


\appendix

\onecolumn

\section{Additional Zero-Shot and Generative Reasoning Benchmarks}
\label{sec:zero_shot}

This section provides the extended downstream reasoning evaluations complementing Section~\ref{sec:zero_shot_main}, including zero-shot accuracy across the remaining five model architectures (LLaMA2-7B, LLaMA2-13B, Qwen2.5-7B, LLaMA3.1-8B, and Qwen3-8B), extreme 50\% compression across all seven model families, as well as advanced generative reasoning benchmarks (HumanEval, MBPP, and MATH500).

\subsection{Extended Zero-Shot Accuracy Benchmarks}

We organize the extended zero-shot evaluations across seven standard benchmarks (ARC-Challenge, ARC-Easy, WinoGrande, HellaSwag, OpenBookQA, PIQA, and BoolQ) into three tables:

\textbf{Performance on LLaMA2 and Qwen2.5 Architectures:} \Cref{tab:llama_qwen_zeroshot} reports the zero-shot accuracy for LLaMA2-7B, LLaMA2-13B, and Qwen2.5-7B under moderate to high parameter retention ratios (70\%--90\%). LoopPrune consistently outperforms state-of-the-art structured pruning baselines, demonstrating that dynamic execution path optimization preserves core reasoning skills significantly better than static module removal.

\textbf{Generalization to LLaMA3.1 and Qwen3:} \Cref{tab:new_models_zeroshot} evaluates LLaMA3.1-8B and Qwen3-8B across the 70\%--90\% retention range, confirming that LoopPrune establishes a new state-of-the-art across diverse foundation model families.

\textbf{Robustness Under Extreme Compression (50\%):} \Cref{tab:50_sparsity_zeroshot} aggregates the evaluation of all seven model families under an extreme compression constraint of 50\% parameter retention. While traditional baseline methods exhibit severe performance degradation due to the loss of physical reasoning depth, LoopPrune sustains robust zero-shot accuracy via Depth-Parameter Decoupling.

\begin{table}[h]
\centering
\caption{Zero-shot accuracy evaluation on LLaMA2-7B, LLaMA2-13B, and Qwen2.5-7B across multiple sparsity levels (70\%--90\% retention). Bold indicates the best performance at each ratio.}
\label{tab:llama_qwen_zeroshot}
\small
\setlength{\tabcolsep}{4pt} 
\resizebox{\textwidth}{!}{%
\begin{tabular}{clccccccccc}
\toprule
\multirow{2}{*}{Model} & \multirow{2}{*}{Method} & \multirow{2}{*}{\makecell{Ratio (\%)}} & \multicolumn{8}{c}{Zero-shot Accuracy $\uparrow$} \\
\cmidrule(lr){4-11}
& & & ARC-c & ARC-e & Wino & Hella & OBQA & PIQA & BoolQ  &  Avg \\
\midrule
\multirow{10}{*}{\makecell{LLaMA2\\-7B}}
& Dense & 100 & 46.25 & 74.62 & 69.06 & 76.01 & 44.20 & 79.11 & 77.68 & 66.70 \\
\cmidrule(lr){2-11}
& RPGE & 90 & \textbf{42.49} & 61.32 & 63.61 & 63.21 & 37.40 & 71.71 & 63.61 & 57.62 \\
& RoPT & 90 & 41.81 & 64.65 & 64.25 & 65.34 & 39.20 & 73.18 & 64.89 & 59.05 \\
& LoopPrune (ours) & 90 & 41.55 & \textbf{68.69} & \textbf{65.67} & \textbf{68.17} & \textbf{40.80} & \textbf{77.09} & \textbf{66.97} & \textbf{61.28} \\
\cmidrule(lr){2-11}
& RPGE & 80 & 34.73 & 58.25 & 58.48 & 57.78 & \textbf{38.80} & 70.89 & 60.58 & 54.22 \\
& RoPT & 80 & 35.41 & 61.11 & 59.83 & 60.42 & 37.60 & 72.47 & 61.44 & 55.47 \\
& LoopPrune (ours) & 80 & \textbf{36.69} & \textbf{64.06} & \textbf{61.01} & \textbf{64.73} & 38.20 & \textbf{74.70} & \textbf{62.94} & \textbf{57.48} \\
\cmidrule(lr){2-11}
& RPGE & 70 & 30.20 & 42.00 & 52.41 & 47.00 & 32.20 & 64.25 & 54.68 & 46.11 \\
& RoPT & 70 & 31.83 & 48.32 & 53.12 & 54.45 & 34.20 & 68.44 & 55.41 & 49.40 \\
& LoopPrune (ours) & 70 & \textbf{33.62} & \textbf{60.14} & \textbf{54.38} & \textbf{61.29} & \textbf{36.80} & \textbf{73.56} & \textbf{57.80} & \textbf{53.94} \\
\midrule
\multirow{10}{*}{\makecell{LLaMA2\\-13B}}
& Dense & 100 & 49.06 & 77.44 & 71.98 & 79.39 & 45.20 & 80.52 & 80.55 & 69.16 \\
\cmidrule(lr){2-11}
& RPGE & 90 & 37.80 & 62.58 & 65.11 & 66.29 & 38.20 & 73.18 & 64.92 & 58.30 \\
& RoPT & 90 & 38.65 & 65.40 & 65.43 & 69.84 & 40.20 & 75.14 & 66.33 & 60.14 \\
& LoopPrune (ours) & 90 & \textbf{40.10} & \textbf{69.36} & \textbf{66.14} & \textbf{73.73} & \textbf{42.00} & \textbf{77.37} & \textbf{68.44} & \textbf{62.45} \\
\cmidrule(lr){2-11}
& RPGE & 80 & 35.41 & 59.43 & 59.67 & 63.28 & 36.60 & 72.36 & 61.83 & 55.51 \\
& RoPT & 80 & 36.18 & 62.16 & 60.85 & 65.43 & 38.20 & 74.37 & 62.63 & 57.12 \\
& LoopPrune (ours) & 80 & \textbf{37.80} & \textbf{66.04} & \textbf{62.27} & \textbf{70.48} & \textbf{40.20} & \textbf{76.55} & \textbf{64.71} & \textbf{59.72} \\
\cmidrule(lr){2-11}
& RPGE & 70 & 30.97 & 42.85 & 53.51 & 52.95 & 33.20 & 66.21 & 55.81 & 47.93 \\
& RoPT & 70 & 32.17 & 52.65 & 54.14 & 59.45 & 35.20 & 70.46 & 57.16 & 51.60 \\
& LoopPrune (ours) & 70 & \textbf{34.30} & \textbf{61.36} & \textbf{55.49} & \textbf{66.09} & \textbf{37.60} & \textbf{75.08} & \textbf{58.99} & \textbf{55.56} \\
\midrule
\multirow{10}{*}{\makecell{Qwen2.5\\-7B}}
& Dense & 100 & 51.11 & 77.36 & 72.85 & 78.93 & 47.20 & 79.71 & 84.68 & 70.26 \\
\cmidrule(lr){2-11}
& RPGE & 90 & \textbf{49.15} & 69.65 & 68.75 & 68.42 & 43.60 & 73.67 & 71.19 & 63.49 \\
& RoPT & 90 & 48.38 & 72.43 & 69.53 & 70.28 & 44.20 & 75.63 & 73.88 & 64.90 \\
& LoopPrune (ours) & 90 & 47.61 & \textbf{76.52} & \textbf{70.64} & \textbf{74.15} & \textbf{45.00} & \textbf{78.13} & \textbf{77.31} & \textbf{67.05} \\
\cmidrule(lr){2-11}
& RPGE & 80 & 45.82 & 68.31 & \textbf{70.32} & 62.54 & 40.60 & 73.72 & 69.66 & 61.57 \\
& RoPT & 80 & 46.08 & 71.25 & 69.30 & 68.45 & 42.00 & 75.41 & 71.16 & 63.38 \\
& LoopPrune (ours) & 80 & \textbf{48.04} & \textbf{74.45} & 68.11 & \textbf{73.00} & \textbf{43.80} & \textbf{77.86} & \textbf{74.07} & \textbf{65.62} \\
\cmidrule(lr){2-11}
& RPGE & 70 & 32.51 & 41.75 & 55.88 & 39.04 & 30.80 & 58.00 & 57.25 & 45.03 \\
& RoPT & 70 & 39.42 & 55.85 & 62.35 & 52.47 & 36.20 & 65.94 & 63.88 & 53.73 \\
& LoopPrune (ours) & 70 & \textbf{47.01} & \textbf{71.55} & \textbf{69.93} & \textbf{73.11} & \textbf{41.60} & \textbf{76.17} & \textbf{71.87} & \textbf{64.46} \\
\bottomrule
\end{tabular}%
}
\end{table}

\begin{table}[h]
\centering
\caption{Zero-shot accuracy evaluation on LLaMA3.1-8B and Qwen3-8B across multiple sparsity levels (70\%--90\% retention). Bold indicates the best performance at each ratio.}
\label{tab:new_models_zeroshot}
\small
\setlength{\tabcolsep}{4pt} 
\resizebox{\textwidth}{!}{%
\begin{tabular}{clccccccccc}
\toprule
\multirow{2}{*}{Model} & \multirow{2}{*}{Method} & \multirow{2}{*}{\makecell{Ratio (\%)}} & \multicolumn{8}{c}{Zero-shot Accuracy $\uparrow$} \\
\cmidrule(lr){4-11}
& & & ARC-c & ARC-e & Wino & Hella & OBQA & PIQA & BoolQ  &  Avg \\
\midrule
\multirow{10}{*}{\makecell{LLaMA3.1\\-8B}}
& Dense & 100 & 53.41 & 81.14 & 73.32 & 78.92 & 44.80 & 81.23 & 82.08 & 70.70 \\
\cmidrule(lr){2-11}
& RPGE & 90 & 48.38 & 68.60 & 69.22 & 66.90 & 40.40 & \textbf{78.45} & 74.92 & 63.84 \\
& RoPT & 90 & 47.10 & 71.21 & 68.11 & 69.37 & 41.20 & 75.68 & 76.39 & 64.15 \\
& LoopPrune (ours) & 90 & \textbf{50.17} & \textbf{74.71} & \textbf{70.64} & \textbf{72.75} & \textbf{42.60} & 77.64 & \textbf{78.41} & \textbf{66.70} \\
\cmidrule(lr){2-11}
& RPGE & 80 & 43.77 & 65.74 & 65.35 & 60.58 & 38.00 & 70.62 & 73.27 & 59.62 \\
& RoPT & 80 & 45.65 & \textbf{72.10} & 66.93 & 64.12 & 39.40 & 72.69 & 71.16 & 61.72 \\
& LoopPrune (ours) & 80 & \textbf{48.55} & 71.51 & \textbf{69.30} & \textbf{69.68} & \textbf{41.40} & \textbf{75.90} & \textbf{76.57} & \textbf{64.70} \\
\cmidrule(lr){2-11}
& RPGE & 70 & 39.76 & 54.17 & 62.12 & 53.03 & 36.80 & 66.21 & 66.67 & 54.11 \\
& RoPT & 70 & 41.89 & 58.33 & 63.85 & 57.03 & 35.20 & 68.55 & 69.05 & 56.27 \\
& LoopPrune (ours) & 70 & \textbf{45.31} & \textbf{65.11} & \textbf{66.69} & \textbf{63.50} & \textbf{39.20} & \textbf{72.31} & \textbf{72.91} & \textbf{60.72} \\
\midrule
\multirow{10}{*}{\makecell{Qwen3\\-8B}}
& Dense & 100 & 56.40 & 80.93 & 67.88 & 74.93 & 41.40 & 77.75 & 86.61 & 69.41 \\
\cmidrule(lr){2-11}
& RPGE & 90 & 49.15 & 67.97 & 63.77 & 63.37 & 38.40 & 72.63 & 79.88 & 62.17 \\
& RoPT & 90 & 50.60 & 70.62 & 64.56 & \textbf{69.50} & 37.60 & 71.33 & 78.13 & 63.19 \\
& LoopPrune (ours) & 90 & \textbf{52.65} & \textbf{74.28} & \textbf{65.75} & 69.00 & \textbf{39.40} & \textbf{74.48} & \textbf{82.26} & \textbf{65.40} \\
\cmidrule(lr){2-11}
& RPGE & 80 & 45.31 & 61.20 & 61.56 & 60.71 & 35.60 & 67.95 & 73.67 & 58.00 \\
& RoPT & 80 & 47.44 & 64.98 & 62.83 & 57.30 & 36.80 & 69.86 & 76.18 & 59.34 \\
& LoopPrune (ours) & 80 & \textbf{50.77} & \textbf{70.96} & \textbf{64.72} & \textbf{66.04} & \textbf{38.40} & \textbf{72.80} & \textbf{80.09} & \textbf{63.40} \\
\cmidrule(lr){2-11}
& RPGE & 70 & 43.17 & 57.37 & 58.96 & 50.04 & 33.20 & 63.93 & 68.35 & 53.57 \\
& RoPT & 70 & 40.78 & 53.03 & 60.38 & 53.89 & 34.40 & 66.05 & 71.19 & 54.25 \\
& LoopPrune (ours) & 70 & \textbf{47.10} & \textbf{64.35} & \textbf{62.59} & \textbf{60.12} & \textbf{36.60} & \textbf{69.53} & \textbf{75.75} & \textbf{59.43} \\
\bottomrule
\end{tabular}%
}
\end{table}

\begin{table}[h]
\centering
\caption{Zero-shot accuracy evaluation under extreme compression constraints (50\% parameter retention) across all model scales and families.}
\label{tab:50_sparsity_zeroshot}
\resizebox{\textwidth}{!}{%
\begin{tabular}{clcccccccc}
\toprule
\multirow{2}{*}{Model} & \multirow{2}{*}{Method} & \multicolumn{8}{c}{Zero-shot Accuracy $\uparrow$} \\
\cmidrule(lr){3-10}
& & ARC-c & ARC-e & Wino & Hella & OBQA & PIQA & BoolQ & Avg \\
\midrule
\multirow{4}{*}{\makecell{LLaMA2\\-7B}}
& Dense & 46.25 & 74.62 & 69.06 & 76.01 & 44.20 & 79.11 & 77.68 & 66.70 \\
\cmidrule(lr){2-10}
& RPGE & 24.91 & 27.69 & 50.12 & 27.68 & 25.80 & 51.47 & 50.49 & 36.88 \\
& RoPT & 25.68 & 29.84 & 50.83 & 29.84 & 26.60 & 53.16 & 51.38 & 38.19 \\
& LoopPrune (ours) & \textbf{27.47} & \textbf{34.39} & \textbf{52.01} & \textbf{34.42} & \textbf{28.00} & \textbf{55.39} & \textbf{52.39} & \textbf{40.58} \\
\midrule
\multirow{4}{*}{\makecell{LLaMA2\\-13B}}
& Dense & 49.06 & 77.44 & 71.98 & 79.39 & 45.20 & 80.52 & 80.55 & 69.16 \\
\cmidrule(lr){2-10}
& RPGE & 26.37 & 28.83 & 50.91 & 32.50 & 26.40 & 52.50 & 51.53 & 38.43 \\
& RoPT & 26.96 & 31.44 & 51.93 & 33.86 & 27.40 & 54.24 & 52.57 & 39.77 \\
& LoopPrune (ours) & \textbf{28.33} & \textbf{35.10} & \textbf{53.28} & \textbf{36.23} & \textbf{28.60} & \textbf{56.53} & \textbf{53.46} & \textbf{41.65} \\
\midrule
\multirow{4}{*}{\makecell{Qwen2.5\\-7B}}
& Dense & 51.11 & 77.36 & 72.85 & 78.93 & 47.20 & 79.71 & 84.68 & 70.26 \\
\cmidrule(lr){2-10}
& RPGE & 25.85 & 27.10 & 50.36 & 26.97 & 26.40 & 50.44 & 50.28 & 36.77 \\
& RoPT & 27.65 & 33.50 & 52.49 & 32.61 & 28.60 & 53.86 & 53.52 & 40.32 \\
& LoopPrune (ours) & \textbf{30.29} & \textbf{40.87} & \textbf{55.41} & \textbf{40.29} & \textbf{32.20} & \textbf{58.11} & \textbf{57.19} & \textbf{44.91} \\
\midrule
\multirow{4}{*}{\makecell{Qwen2.5\\-14B}}
& Dense & 58.87 & 79.17 & 75.37 & 82.90 & 45.00 & 82.10 & 85.23 & 72.66 \\
\cmidrule(lr){2-10}
& RPGE & 26.37 & 27.65 & 51.38 & 27.52 & 23.60 & 51.47 & 51.31 & 37.04 \\
& RoPT & 29.52 & 34.68 & 53.67 & 32.84 & 26.60 & 54.19 & 53.82 & 40.76 \\
& LoopPrune (ours) & \textbf{33.96} & \textbf{42.00} & \textbf{57.22} & \textbf{41.11} & \textbf{31.00} & \textbf{59.30} & \textbf{58.35} & \textbf{46.13} \\
\midrule
\multirow{4}{*}{\makecell{LLaMA3.1\\-8B}}
& Dense & 53.41 & 81.14 & 73.32 & 78.92 & 44.80 & 81.23 & 82.08 & 70.70 \\
\cmidrule(lr){2-10}
& RPGE & 31.48 & 37.79 & 55.33 & 36.84 & 29.60 & 60.23 & 55.44 & 43.82 \\
& RoPT & 33.79 & 42.85 & 57.22 & 41.92 & 31.20 & 57.13 & 58.93 & 46.15 \\
& LoopPrune (ours) & \textbf{37.20} & \textbf{49.03} & \textbf{59.98} & \textbf{48.10} & \textbf{33.40} & \textbf{63.38} & \textbf{63.73} & \textbf{50.69} \\
\midrule
\multirow{4}{*}{\makecell{Qwen3\\-8B}}
& Dense & 56.40 & 80.93 & 67.88 & 74.93 & 41.40 & 77.75 & 86.61 & 69.41 \\
\cmidrule(lr){2-10}
& RPGE & 34.47 & 36.11 & 53.59 & 34.92 & 28.20 & 58.38 & 57.28 & 43.28 \\
& RoPT & 31.23 & 41.92 & 55.17 & 40.11 & 30.00 & 55.50 & 61.07 & 45.00 \\
& LoopPrune (ours) & \textbf{37.80} & \textbf{47.73} & \textbf{57.30} & \textbf{45.30} & \textbf{31.60} & \textbf{61.26} & \textbf{64.89} & \textbf{49.41} \\
\midrule
\multirow{4}{*}{\makecell{Qwen3.5\\-9B}}
& Dense & 55.80 & 74.16 & 73.09 & 78.07 & 42.60 & 80.30 & 89.17 & 70.46 \\
\cmidrule(lr){2-10}
& RPGE & 26.62 & 35.56 & 51.54 & 36.43 & 27.20 & 54.46 & 58.72 & 41.50 \\
& RoPT & 34.13 & 48.15 & 55.72 & 50.15 & 30.20 & 60.12 & 66.18 & 49.24 \\
& LoopPrune (ours) & \textbf{40.10} & \textbf{56.65} & \textbf{58.41} & \textbf{59.35} & \textbf{32.60} & \textbf{66.59} & \textbf{71.80} & \textbf{55.07} \\
\bottomrule
\end{tabular}%
}
\end{table}

\subsection{Advanced Generative Reasoning}
\label{sec:adv_reasoning}

To rigorously test generative and structural reasoning, which require strict algorithmic logic and precise edge-case handling, we evaluate the Qwen3.5-9B model on HumanEval, MBPP, and the MATH (500 subset) benchmarks.

As shown in Table~\ref{tab:advanced_reasoning}, standard static pruning permanently severs the sequential reasoning chain, frequently causing catastrophic failures in these fragile tasks (e.g., at 50\% retention, LLM-Pruner and RPGE collapse to $<20\%$ on HumanEval). LoopPrune's iterative execution effectively sustains the structural integrity necessary for complex deductions, massively outperforming all baselines and preserving substantial reasoning capacity even under aggressive compression.

\begin{table}[h]
\centering
\caption{Advanced generative reasoning evaluation on Qwen3.5-9B. LoopPrune natively preserves algorithmic rigor significantly better than static pruning baselines.}
\label{tab:advanced_reasoning}
\small
\setlength{\tabcolsep}{8pt}
\begin{tabular}{lcccc}
\toprule
\textbf{Method} & \textbf{Target Retention} & \textbf{HumanEval (\%)} & \textbf{MBPP (\%)} & \textbf{MATH500 (\%)} \\
\midrule
Dense (Original) & 100\% & 70.73 & 56.00 & 55.60 \\
\midrule
LLM-Pruner & 70\% & 28.66 & 22.40 & 21.00 \\
SliceGPT & 70\% & 40.85 & 31.60 & 30.20 \\
ShortGPT & 70\% & 45.12 & 33.40 & 35.00 \\
RPGE & 70\% & 38.41 & 29.80 & 28.20 \\
RoPT & 70\% & 36.59 & 26.80 & 28.40 \\
LoopPrune (Ours) & 70\% & \textbf{51.83} & \textbf{40.20} & \textbf{39.20} \\
\midrule
LLM-Pruner & 50\% & 16.46 & 17.20 & 17.60 \\
SliceGPT & 50\% & 18.90 & 17.80 & 17.20 \\
ShortGPT & 50\% & 24.39 & 20.60 & 19.20 \\
RPGE & 50\% & 19.51 & 16.40 & 14.20 \\
RoPT & 50\% & 21.95 & 15.80 & 15.80 \\
LoopPrune (Ours) & 50\% & \textbf{34.76} & \textbf{26.80} & \textbf{25.20} \\
\bottomrule
\end{tabular}
\end{table}

\section{Implementation Details}
\label{sec:impl_details}

\subsection{Decoding Strategy and End-to-End Evolutionary Pipeline}
\label{sec:app_pipeline}

To facilitate a comprehensive understanding of the LoopPrune framework, we detail the core algorithmic procedures in this section.

\textbf{Chromosome Decoding.} Algorithm~\ref{alg:decode} specifically details the chromosome decoding strategy utilized during fitness evaluation and final model execution. This decoding mechanism is responsible for translating the discrete loop-based chromosome into a valid forward-pass execution path, properly handling the unrolling of coherent loop blocks.

\textbf{End-to-End Pipeline.} Algorithm~\ref{alg:pipeline} outlines the complete execution process of the LoopPrune framework. The pipeline consists of three main phases: (1) multi-tier initialization to jump-start the search, (2) the core evolutionary loop enhanced by periodic local search, and (3) final model extraction and lightweight recalibration.

\begin{algorithm}[h]
\caption{Chromosome Decoding Strategy}\label{alg:decode}
\begin{algorithmic}[1]
\REQUIRE Chromosome $\mathbf{c} \in \{0, \ldots, K\}^{2L}$
\ENSURE Execution path $\pi$
\STATE $\pi \leftarrow []$, $i \leftarrow 0$
\WHILE{$i < 2L$}
    \IF{$c_i = 0$}
        \STATE $i \leftarrow i + 1$ \hfill $\triangleright$ Skip module
    \ELSE
        \IF{$c_i = 1$}
            \STATE Append $\mathcal{M}_i$ to $\pi$ \hfill $\triangleright$ Single execution
            \STATE $i \leftarrow i + 1$
        \ELSE
            \STATE $v \leftarrow c_i$ \hfill $\triangleright$ $c_i \geq 2$: Loop Block Start
            \STATE Identify span $[i, j]$ such that $\forall x \in [i, j], c_x = v$
            \STATE $\mathcal{B} \leftarrow [\mathcal{M}_i, \ldots, \mathcal{M}_j]$
            \FOR{$step = 1$ \textbf{to} $v$}
                \STATE Append $\mathcal{B}$ to $\pi$ \hfill $\triangleright$ Repeat block $v$ times
            \ENDFOR
            \STATE $i \leftarrow j + 1$
        \ENDIF
    \ENDIF
\ENDWHILE
\STATE \textbf{return} $\pi$
\end{algorithmic}
\end{algorithm}

\begin{algorithm}[h]
\caption{The Complete End-to-End LoopPrune Pipeline}\label{alg:pipeline}
\begin{algorithmic}[1]
\REQUIRE Dense LLM $\mathcal{M}$, Calibration Data $\mathcal{D}_{cal}$, Generations $G$.
\ENSURE Compressed LLM $\mathcal{M}^*$.

\item[] \textbf{// 1. Initialization Phase}
\STATE $P_0 \leftarrow \text{MultiTierInit}(\mathcal{M}, \mathcal{D}_{cal})$
\STATE $\text{EvaluateFitnessAndConstraints}(P_0)$
\STATE $c_{best} \leftarrow \text{GetBest}(P_0)$

\item[] \textbf{// 2. Evolutionary Search}
\FOR{$g = 1$ \textbf{to} $G$}
    \STATE $P_{new} \leftarrow \emptyset$
    \WHILE{$|P_{new}| < |P_{g-1}|$}
        \STATE $p_1, p_2 \leftarrow \text{Selection}(P_{g-1})$
        \STATE $c_1, c_2 \leftarrow \text{Crossover}(p_1, p_2)$
        \STATE $c_1, c_2 \leftarrow \text{MultiStrategyMutation}(c_1, c_2)$
        \STATE $P_{new} \leftarrow P_{new} \cup \{c_1, c_2\}$
    \ENDWHILE
    \STATE $\text{EvaluateFitnessAndConstraints}(P_{new})$
    
    \IF{$\text{IsPeriodicTrigger}(g)$}
        \STATE $c_{local} \leftarrow \text{LocalSearch}(\text{GetBest}(P_{new}))$ \hfill $\triangleright$ \textit{Periodic Local Search}
        \STATE $P_{new} \leftarrow \text{UpdateElite}(P_{new}, c_{local})$
    \ENDIF
    
    \STATE $P_g \leftarrow P_{new}$
    \STATE $c_{best} \leftarrow \text{UpdateBest}(c_{best}, P_g)$
\ENDFOR

\item[] \textbf{// 3. Execution \& Fine-Tuning}
\STATE $\mathcal{M}_{pruned} \leftarrow \text{PathDecoding}(\mathcal{M}, c_{best})$ \hfill $\triangleright$ \textit{Extract Best Individual}
\STATE $\mathcal{M}^* \leftarrow \text{RMSNormFineTuning}(\mathcal{M}_{pruned}, \mathcal{D}_{cal})$
\STATE \textbf{return} $\mathcal{M}^*$
\end{algorithmic}
\end{algorithm}

\subsection{Elite Transfer Mapping Function}
When transferring an elite chromosome from a source model $M_S$ (with $2L_S$ modules) to a target model $M_T$ (with $2L_T$ modules), we apply a proportional index mapping function $\phi: \mathbb{Z}^{2L_S} \to \mathbb{Z}^{2L_T}$. Specifically, the $i$-th gene in the target chromosome is assigned the value from the source chromosome at index:
\begin{equation}
    j = \min\left(\left\lfloor i \times \frac{2L_S}{2L_T} \right\rfloor, 2L_S - 1\right)
\end{equation}
This nearest-neighbor interpolation strictly scales the lengths of contiguous loop blocks, thereby preserving their structural integrity and front-middle-back execution patterns during the cross-model transfer process.

\subsection{Adaptive Mutation Rate Formulation}
The adaptive mutation strategy scales the base mutation rate $p_m$ dynamically according to the individual's relative performance. Let $\rho = f(\mathbf{c}) / \bar{f}$ denote the performance ratio, where $f(\mathbf{c})$ is the individual's perplexity and $\bar{f}$ is the population average perplexity. The adjusted mutation rate $p'_m$ is defined as a piecewise function:
\begin{equation}
    p'_m = \begin{cases}
    0.5 p_m, & \text{if } \rho < 0.9 \text{ (Elite performers)} \\
    p_m, & \text{if } 0.9 \le \rho \le 1.1 \text{ (Average performers)} \\
    1.5 p_m, & \text{if } \rho > 1.1 \text{ (Poor performers)}
    \end{cases}
\end{equation}
This assignment ensures that highly-fit structures are protected from destructive mutations, while suboptimal performers undergo aggressive exploration to escape local minima.

\subsection{Local Search Execution Logic}
The periodic local search acts as a fine-grained hill-climbing refinement to optimize loop multiplicities. When triggered, it operates on the best-performing individual $\mathbf{c}^*$ for a maximum of $5$ iterations. During each iteration, the procedure traverses the gene positions strictly sequentially from $i=0$ to $2L-1$. 

At each position $i$, it evaluates the fitness impact of incrementing ($c_i + 1$) or decrementing ($c_i - 1$) the execution count. If a modification improves the fitness without violating the predefined maximum parameter retention constraint ($\eta_{\text{target}}$), the update is accepted greedily and immediately. The local search terminates early if a full sequential pass over the chromosome yields no further improvements.

\subsection{RMSNorm Fine-tuning Configuration}
After the evolutionary search phase identifies the best-performing architecture, we apply a lightweight fine-tuning procedure to adapt the RMSNorm layers to the new execution path. This step is crucial because transformer RMSNorm layers are originally trained end-to-end with their adjacent attention and FFN modules. When modules are recombined or iteratively reused through our loop-based execution, these normalization layers encounter out-of-distribution activations, leading to suboptimal performance.

\textbf{Data Preparation.} We tokenize the WikiText-2 training set into continuous token sequences, then slice them into non-overlapping windows of length 1,024 tokens. We use 1,024 training windows for the recalibration process (consistent with Section~\ref{sec:exp} and Appendix~\ref{sec:calibration_ablation}).

\textbf{Training Configuration.} The fine-tuning runs with the following hyperparameters:
\begin{itemize}
    \item Learning rate: $1 \times 10^{-4}$ with AdamW optimizer
    \item Weight decay: 0.01
    \item Learning rate schedule: Linear warmup for 100 steps, followed by linear decay
    \item Gradient clipping: Maximum norm of 1.0
    \item Processing: One window per iteration (effective batch size of 1)
\end{itemize}

\textbf{Mixed Precision Training.} To ensure numerical stability while maintaining memory efficiency, we employ a mixed precision strategy. RMSNorm layers are kept in FP32 precision, while all other model parameters remain in FP16. Automatic mixed precision (AMP) is enabled during both forward and backward passes, allowing FP32 RMSNorm computations while other operations use FP16.

\textbf{Model Selection.} We evaluate the model on the validation set after each epoch and save the checkpoint with the lowest perplexity. This best checkpoint is then used for final evaluation on downstream tasks.

\section{Inference Efficiency at Scale and KV-Cache Behavior}
\label{sec:app_inference_scale}

Characterizing real-time deployment requires evaluating beyond batch size 1, particularly regarding KV-cache behavior when attention blocks are executed iteratively. As evaluated in Table~\ref{tab:efficiency_full}, our baseline latency metrics utilize $L_{\text{in}}=128, L_{\text{out}}=128$. In this regime, the overall memory footprint is heavily dominated by Fixed Memory (Model Parameters + Framework Context), while per-sample Dynamic Overhead (KV Cache and Activations) scaling with batch size remains modest.

\subsection{Memory Footprint Scaling \& Step-Indexed KV-Cache Allocation}
Because LoopPrune cuts the massive fixed parameter footprint (reducing FP16 weights from $\sim$138.0~GB in dense LLaMA2-70B to $\sim$68.7~GB at 50\% retention), it provides substantial deployment headroom. When an attention block is executed multiple times within a loop, each execution step receives distinct hidden representations and therefore maintains an independent step-indexed KV-cache slot to preserve exact mathematical equivalence between prefill and autoregressive decoding.

Crucially, because modern extra-large LLMs such as LLaMA2-70B employ Grouped-Query Attention (GQA; 8 KV heads with head dimension 128 across 80 layers, requiring only $\sim$0.08~GB of FP16 KV-cache per 256-token sequence in the dense model), the per-step KV-cache footprint is very small. Moreover, since LoopPrune's effective executed depth at 50\% retention is $\sim$78\% of the dense model (Table~\ref{tab:gene_distribution}), total KV-cache consumption remains \textit{strictly smaller} than that of the dense baseline despite looped attention steps. Table~\ref{tab:memory_scaling} illustrates the analytical memory scaling across batch sizes.

\begin{table}[h]
\centering
\caption{Projected aggregate memory distribution for LLaMA2-70B across larger batch sizes ($L_{\text{in}}=128, L_{\text{out}}=128$, FP16, GQA with 8 KV heads) under the 4$\times$ A100-80GB (TP=4) setup. Fixed memory includes weights and framework context; Dynamic KV/Act scales proportionally to effective executed depth ($\sim$78\% for LoopPrune at 50\% retention).}
\label{tab:memory_scaling}
\small
\setlength{\tabcolsep}{6pt}
\begin{tabular}{lcccc}
\toprule
\textbf{Method (LLaMA2-70B)} & \textbf{Batch Size} & \textbf{Fixed Memory} & \textbf{Dynamic KV/Act (est.)} & \textbf{Total VRAM Footprint} \\
\midrule
Dense (Original) & BS = 1  & $\sim$151.7 GB & $\sim$0.2 GB & 151.9 GB \\
Dense (Original) & BS = 8  & $\sim$151.7 GB & $\sim$1.6 GB & 153.3 GB \\
Dense (Original) & BS = 16 & $\sim$151.7 GB & $\sim$3.2 GB & 154.9 GB \\
\midrule
LoopPrune (50\%) & BS = 1  & $\sim$77.3 GB  & $\sim$0.2 GB & \textbf{77.5 GB} \\
LoopPrune (50\%) & BS = 8  & $\sim$77.3 GB  & $\sim$1.3 GB & \textbf{78.6 GB} \\
LoopPrune (50\%) & BS = 16 & $\sim$77.3 GB  & $\sim$2.6 GB & \textbf{79.9 GB} \\
\bottomrule
\end{tabular}
\end{table}

\subsection{Decoding Throughput Scaling}
To understand the system-level behavior of our dynamic execution path, we evaluate decoding throughput (System Tokens / Second during autoregressive generation) across larger batch sizes on LLaMA2-70B in Table~\ref{tab:throughput_scaling} using the same 4$\times$ A100-80GB (TP=4) node as Table~\ref{tab:efficiency_full}.

\begin{table}[h]
\centering
\caption{System decoding throughput comparison (Tokens / Second) on LLaMA2-70B across larger batch sizes ($L_{\text{in}}=128, L_{\text{out}}=128$, FP16) measured on the same 4$\times$ NVIDIA A100-SXM4 80GB (TP=4) setup as Table~\ref{tab:efficiency_full}.}
\label{tab:throughput_scaling}
\small
\setlength{\tabcolsep}{7pt}
\begin{tabular}{lcccc}
\toprule
\textbf{Method (LLaMA2-70B)} & \textbf{Target Retention} & \textbf{BS = 1 (Tok/s)} & \textbf{BS = 8 (Tok/s)} & \textbf{BS = 16 (Tok/s)} \\
\midrule
Dense (Original)               & 100\% & 17.92 & 132.6 & 248.5 \\
SliceGPT (Baseline)            & 50\%  & 21.79 & 148.3 & 263.2 \\
LoopPrune (Full)               & 50\%  & 22.51 & 164.8 & 311.4 \\
\textit{LoopPrune (Skip-Only)} & 50\%  & \textbf{33.41} & \textbf{244.1} & \textbf{452.7} \\
\bottomrule
\end{tabular}
\end{table}

As Table~\ref{tab:throughput_scaling} demonstrates, LoopPrune maintains consistent relative speedup as batch size grows, widening its throughput advantage over SliceGPT:
\begin{itemize}
    \item \textbf{Depth-Proportional Scaling Without Auxiliary Layers:} Because multi-layer looped blocks in 70B models exceed on-chip L2 cache capacity, repeated blocks are re-read from HBM during execution, so wall-clock throughput tracks the effective execution depth ($\sim$78\% for \textit{Full}, sustaining roughly 1.24--1.26$\times$ throughput relative to Dense; and $\sim$50\% for \textit{Skip-Only}, achieving roughly 1.82--1.86$\times$ across batch sizes). Crucially, because LoopPrune introduces no auxiliary projection matrices, its scaling slope cleanly mirrors that of standard dense Transformers.
    \item \textbf{Overcoming Auxiliary Rotation Bottlenecks:} Structured pruning methods such as SliceGPT require online execution of dense orthogonal rotation matrices between layers. As batch size increases and decoding shifts toward compute-bound matrix multiplications, this extra rotation overhead degrades SliceGPT's relative speedup from 1.22$\times$ (BS=1) down to 1.06$\times$ (BS=16), whereas \textit{LoopPrune (Full)} sustains $\sim$1.25$\times$ throughput (+18.3\% faster than SliceGPT at BS=16).
\end{itemize}
Note that while Tables~\ref{tab:efficiency_full} and~\ref{tab:throughput_scaling} keep the 4$\times$ A100-80GB (TP=4) configuration fixed across all methods for apples-to-apples latency comparison---where the aggregate footprint at 50\% retention (77.5~GB at BS=1; 79.9~GB projected at BS=16) includes replicated multi-GPU framework and communication contexts---reducing the FP16 model weights to $\sim$68.7~GB makes single-GPU (1$\times$ A100-80GB) deployment feasible for low-batch, short-context serving in memory-constrained environments, whereas larger batch sizes or longer sequences still require multi-GPU serving or quantization to accommodate allocator overhead, activations, and KV-cache growth.

\section{Further Ablation Studies}
\label{sec:further_ablation}

\subsection{Impact of the Iterative Loop Mechanism}
\label{sec:loop_ablation_main}

To explicitly validate the core contribution of our proposed iterative execution paradigm, we conduct an ablation study targeting the loop mechanism itself. By restricting the maximum gene multiplicity $K$ to $1$ during the evolutionary search, we disable any iterative block execution. This forces the framework to degenerate into a standard ``Skip-Only'' module selection process that strictly matches standard static pruning (Iso-FLOP and Iso-Latency).

\subsubsection{Deconstructing Execution: Parameter-Compute Trade-off}
\label{sec:param_compute_tradeoff}
Optimizing for unique parameters decouples the memory footprint from the executed compute steps. To transparently characterize this efficiency trade-off, we isolate the gains of our search methodology from the overhead of extra executed compute.

\begin{table}[h]
\centering
\caption{Deconstructing execution efficiency on LLaMA2-13B (WikiText-2). ``Ours (Skip-Only)'' matches FLOPs/latency with RoPT, while ``LoopPrune (Full)'' matches unique parameters.}
\label{tab:skip_only}
\small
\setlength{\tabcolsep}{6pt}
\begin{tabular}{lcccc}
\toprule
\textbf{Method} & \textbf{Target Retention} & \textbf{Effective Depth} & \textbf{Executed FLOPs / Latency} & \textbf{PPL} \\
\midrule
Dense (Original) & 100\% & 40 & 1.00$\times$ & 4.90 \\
\midrule
RoPT (Baseline) & 70\% & 28 & $\sim$0.70$\times$ & 12.91 \\
Ours (Skip-Only) & 70\% & 28 & $\sim$0.70$\times$ (Iso-FLOP \& Iso-Latency) & 7.43 \\
LoopPrune (Full) & 70\% & 36 & $\sim$0.90$\times$ (Iso-Parameter vs. RoPT) & \textbf{6.59} \\
\midrule
RoPT (Baseline) & 50\% & 20 & $\sim$0.50$\times$ & 21.05 \\
Ours (Skip-Only) & 50\% & 20 & $\sim$0.50$\times$ (Iso-FLOP \& Iso-Latency) & 11.98 \\
LoopPrune (Full) & 50\% & 31 & $\sim$0.78$\times$ (Iso-Parameter vs. RoPT) & \textbf{10.03} \\
\bottomrule
\end{tabular}
\end{table}

As detailed in Table~\ref{tab:skip_only}, when restricted to strictly sequential execution, our \textit{Skip-Only} variant massively outperforms the baseline (e.g., reducing PPL from 12.91 to 7.43 at 70\% retention). This definitively proves the superiority of our dynamic execution-path formulation, entirely independent of any loop-induced compute. Furthermore, the full loop mechanism is essential for fully decoupling depth from parameter count, further dropping the Iso-Parameter PPL to 10.03 at 50\% retention while naturally bounding the dynamic compute overhead.

\subsubsection{Impact on Zero-Shot Reasoning}
\label{sec:loop_reasoning_ablation}

\begin{table}[h]
\centering
\caption{Ablation on downstream reasoning tasks for the iterative loop mechanism using LLaMA2-13B at 70\% parameter retention. The ``LoopPrune (Full)'' configuration effectively reclaims reasoning depth without introducing new parameters.}
\label{tab:loop_ablation}
\small
\setlength{\tabcolsep}{4.5pt}
\begin{tabular}{lccccccccc}
\toprule
\multirow{2}{*}{Method} & \multirow{2}{*}{Wiki2↓} & \multicolumn{8}{c}{Zero-shot Accuracy↑} \\
\cmidrule(lr){3-10}
& & ARC-c & ARC-e & Wino & Hella & OBQA & PIQA & BoolQ & Avg \\
\midrule
RoPT & 12.91 & 32.17 & 52.65 & 54.14 & 59.45 & 35.20 & 70.46 & 57.16 & 51.60 \\
Ours (Skip-Only) & 7.43 & 31.40 & 59.68 & 52.80 & 67.11 & 34.40 & 74.54 & 59.30 & 54.18 \\
LoopPrune (Full) & \textbf{6.59} & \textbf{34.30} & \textbf{61.36} & \textbf{55.49} & 66.09 & \textbf{37.60} & \textbf{75.08} & 58.99 & \textbf{55.56} \\
\bottomrule
\end{tabular}
\end{table}

As detailed in Table~\ref{tab:loop_ablation}, restricting the model to a strictly sequential execution path (\textit{Ours (Skip-Only)}) leads to noticeable degradations in overall capacity compared to the \textit{LoopPrune (Full)} model. Without the ability to dynamically reuse pre-trained primitives, the average zero-shot reasoning accuracy drops by 1.38 points. By restoring the lost depth through optimized loops, the full model achieves superior performance on five out of seven reasoning tasks.

Importantly, even when completely stripped of the iterative loop mechanism, our \textit{Skip-Only} variant still significantly outperforms the strongest baseline, RoPT, by a wide margin (e.g., yielding a 5.48 PPL reduction and a 2.58\% gain in average accuracy). This secondary finding highlights that our specialized evolutionary search and multi-tier initialization strategies are highly effective in their own right, discovering vastly superior sub-networks before the loop mechanism even amplifies them.

\subsection{Allocation and Synergy of Initialization Strategies}

\subsubsection{Empirical Justification}

\begin{wrapfigure}{r}{0.45\textwidth} 
\vspace{-8mm}
\centering
\includegraphics[width=0.45\textwidth]{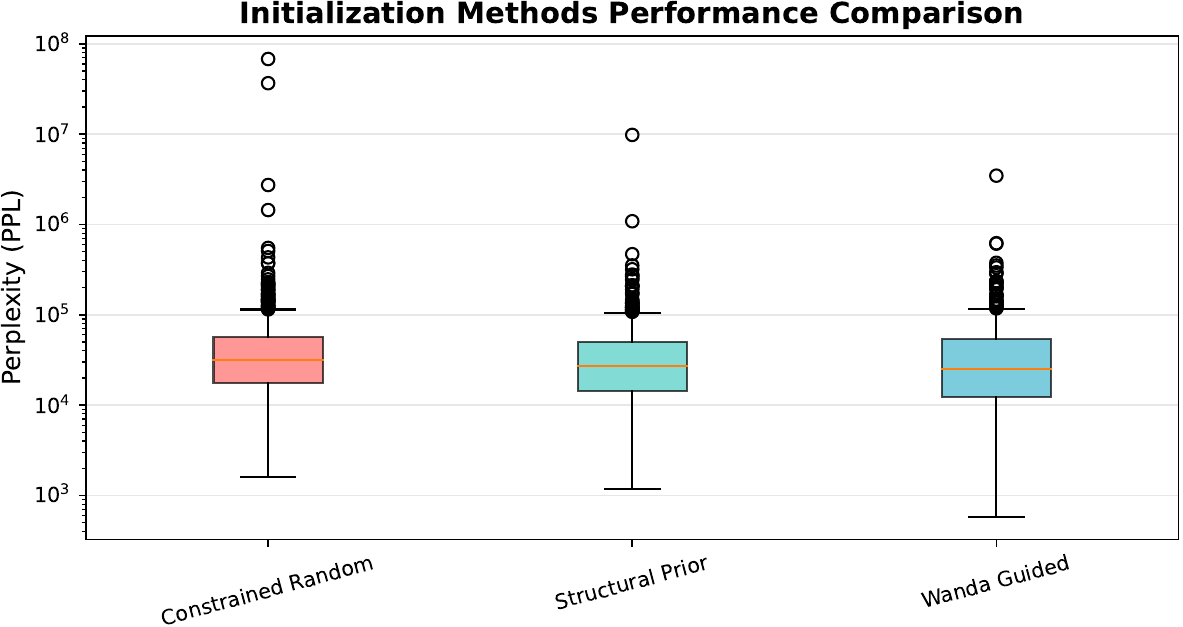}
\caption{Box plots of zero-shot perplexity (PPL) distributions for different initialization strategies on LLaMA2-7B. Each method is evaluated across 640 randomly generated seed individuals. The y-axis is on a logarithmic scale.}
\label{fig:init_boxplot}
\vspace{-6mm}
\end{wrapfigure}

To ground our population allocation in empirical data, we first analyze the raw quality of seed individuals generated independently by the three non-elite strategies. By randomly sampling 640 individuals for each method on LLaMA2-7B, we evaluate their zero-shot perplexity prior to evolutionary refinement. 

As depicted in Figure~\ref{fig:init_boxplot}, the \textit{Wanda Guided} strategy demonstrates the most significant advantage, achieving the lowest perplexity and the tightest variance by protecting critical modules. The \textit{Structural Prior} follows, providing a stable macroscopic heuristic. Conversely, the \textit{Constrained Random} approach yields the poorest overall quality with an extremely high variance, underscoring the fragility of the loop-enabled search space when relying on unguided sampling.

Guided by these performance distributions, alongside the proven superiority of elite individuals demonstrated earlier, we explicitly partition the starting population to balance strong exploitation with necessary genetic diversity. Consequently, the initialization employs a hierarchical split: 60\% is allocated to elite transfer to ensure rapid convergence, 20\% to Wanda-guided and 15\% to structural priors reflecting their robust empirical quality, and a residual 5\% to constrained random to inject diversity while preventing overall population degradation. Furthermore, to complement this initialization, Local Search is triggered every 10 generations for fine-grained refinement.

\subsubsection{Synergy of Initialization Components}

\begin{table}[h]
\centering
\caption{Ablation study of initialization strategies on LLaMA2-13B at 50\% parameter retention. Each row represents the incremental addition of a specific initialization prior. The Gain is calculated relative to the Pure Random baseline.}
\label{tab:init_mix_ablation}
\small
\setlength{\tabcolsep}{2pt}
\begin{tabular}{llcc}
\toprule
\textbf{Configuration} & \textbf{Initialization Strategy Breakdown} & \textbf{Final PPL} & \textbf{Gain} \\
\midrule
Pure Random & 100\% Random & 21.25 & - \\
+ Wanda Guidance & 80\% Random + 20\% Wanda & 20.84 & +1.9\% \\
+ Structural Priors & 65\% Random + 20\% Wanda + 15\% Structural & 20.51 & +3.5\% \\
Full Mix (Ours) & 5\% Random + 20\% Wanda + 15\% Structural + 60\% Elite Transfer & \textbf{17.27} & \textbf{+18.7\%} \\
\bottomrule
\end{tabular}
\end{table}

Beyond the isolated quality of initial seeds, we further investigate how these components synergize to enhance the final evolutionary outcome. Using LLaMA2-13B at a 50\% parameter retention ratio, we start from a purely random baseline and incrementally integrate our proposed heuristic priors and elite transfer mechanisms.

As reported in Table~\ref{tab:init_mix_ablation}, relying exclusively on random sampling (\textit{Pure Random}) yields a suboptimal final perplexity of 21.25, indicating that the evolutionary search struggles to efficiently navigate the vast loop-enabled space without structural guidance. Introducing 20\% Wanda-guided individuals provides an initial 1.9\% gain by protecting highly sensitive modules. The further inclusion of 15\% Structural Priors establishes a more robust macroscopic topology, yielding a cumulative 3.5\% improvement over the baseline.

Crucially, the most substantial performance leap occurs with the integration of 60\% Elite Transfer (\textit{Full Mix}). This addition drops the perplexity significantly to 17.27, representing an 18.7\% total gain. These results clearly demonstrate that while heuristic and data-driven priors (Structural and Wanda) provide necessary foundational stability, their individual improvements are relatively modest compared to Elite Transfer. The cross-model structural knowledge inherited through historical elites acts as the primary driver for discovering top-tier execution paths.

\subsection{Sensitivity to Calibration Data and Hyperparameters}
\label{sec:calibration_ablation}

While LoopPrune fundamentally relies on evolutionary architecture discovery, the fitness evaluation during the search phase necessitates a calibration dataset. To thoroughly investigate the robustness and sensitivity of LoopPrune to these calibration settings, we conducted an ablation study on the influence of calibration sequence length and the choice of calibration dataset.

\begin{figure*}[t]
\centering
\includegraphics[width=\textwidth]{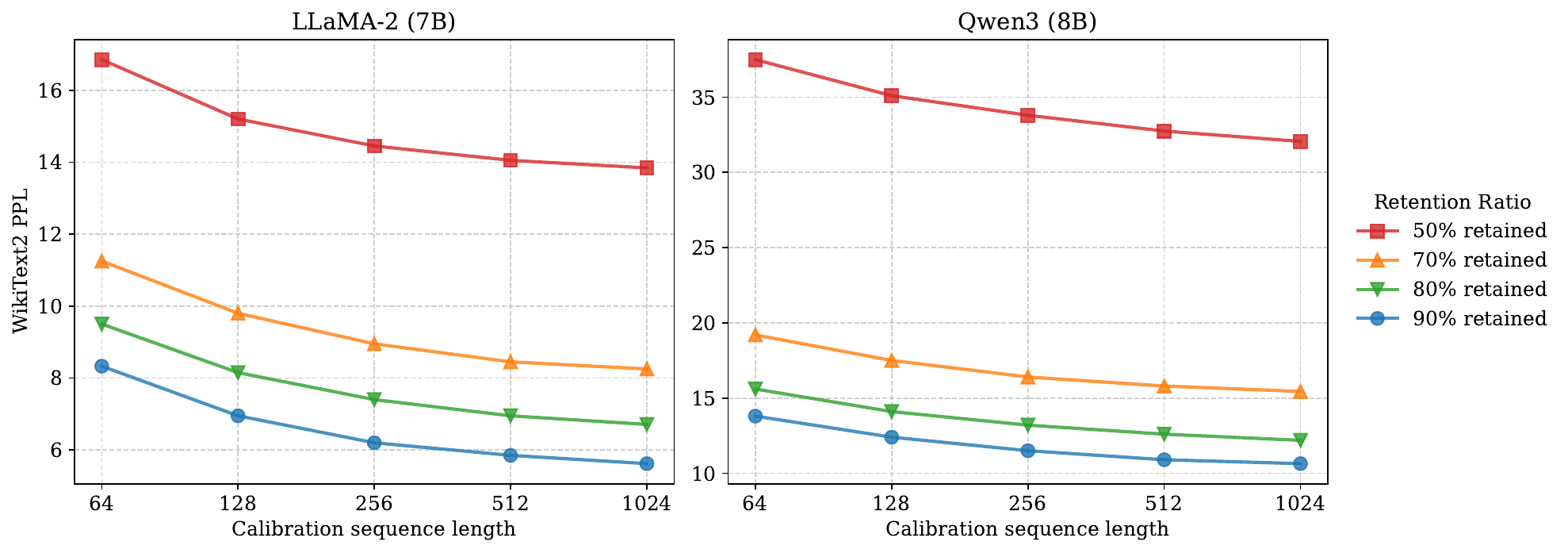}
\caption{The effect of the calibration sequence length on the WikiText-2 perplexity. Results are shown for LLaMA2-7B (left) and Qwen3-8B (right) across multiple parameter retention ratios (50\%, 70\%, 80\%, and 90\%). Longer calibration sequences consistently improve final model quality.}
\label{fig:seq_len_ablation}
\end{figure*}

\textbf{Effect of Sequence Length.} The sequence length of the calibration data directly dictates the context window available for the model to minimize its calibration loss. Figure~\ref{fig:seq_len_ablation} illustrates the WikiText-2 perplexity of the compressed LLaMA2-7B and Qwen3-8B models across varying calibration sequence lengths (from 64 to 1024) at multiple sparsity levels (50\%, 70\%, 80\%, and 90\% retention). As expected, increasing the calibration sequence length consistently yields better (lower) perplexity across all configurations. The performance gain is particularly pronounced when scaling from extremely short sequences (e.g., 64) to moderate lengths (e.g., 256). Beyond a sequence length of 512, the marginal improvement begins to saturate. Consequently, to balance computational overhead during the evolutionary search with optimal final performance, we adopted a sequence length of 1024 for our main experiments. It is also notable that higher sparsity levels (e.g., 50\% retention) exhibit a higher absolute sensitivity to truncated context lengths.

\begin{table}[h]
\centering
\caption{The effect of different calibration datasets (PTB vs. WikiText-2) on the final WikiText-2 test perplexity of LLaMA2-7B. The calibration sequence length is fixed at 1024.}
\label{tab:dataset_ablation}
\small
\setlength{\tabcolsep}{12pt}
\begin{tabular}{lcccc}
\toprule
\multirow{2}{*}{\textbf{Calibration Dataset}} & \multicolumn{4}{c}{\textbf{Retention Ratio}} \\
\cmidrule(lr){2-5}
& \textbf{90\%} & \textbf{80\%} & \textbf{70\%} & \textbf{50\%} \\
\midrule
PTB & 5.72 & 6.84 & 8.42 & 14.15 \\
WikiText-2 & 5.62 & 6.71 & 8.25 & 13.84 \\
\bottomrule
\end{tabular}
\end{table}

\textbf{Influence of Calibration Dataset.} We further examined whether the domain of the calibration data biases the final compressed model. Table~\ref{tab:dataset_ablation} compares the WikiText-2 test perplexity when LoopPrune is calibrated using the PTB \citep{marcus1993building} dataset versus the WikiText-2 training set (both using a fixed sequence length of 1024). Calibrating on PTB leads to a slight but consistent increase in WikiText-2 test perplexity compared to calibrating on the in-domain WikiText-2 dataset. For instance, at 70\% retention, calibrating on PTB yields a perplexity of 8.42, while WikiText-2 calibration achieves 8.25. This indicates that while in-domain calibration provides a marginal advantage, LoopPrune remains highly robust to cross-domain calibration, successfully identifying universally effective iterative execution paths rather than heavily overfitting to the specific calibration distribution.

\subsection{Impact of Genetic Selection and Crossover Strategies}

While selection and crossover are indispensable operations in any Genetic Algorithm, their specific formulations dramatically alter the search efficiency within our loop-enabled topological space. To evaluate their impact, we incrementally ``unpack'' our optimal configuration (Top-20 selection with Two-point crossover, denoted as the \textit{Baseline GA} in Table \ref{tab:advanced_ablation}) starting from a naive vanilla setup. 

\textbf{Selection Mechanism: Top-20.} In a standard GA, selection is often fully random or uses weak tournament pressure. Our \textit{Top-20 selection} strategy strictly truncates the mating pool to only the top 20\% of valid individuals ranked by fitness. Two distinct parents are uniformly sampled exclusively from this elite fraction. Given the vastness of the loop-multiplicity search space ($K^{2L}$), this aggressive truncation heavily biases the search toward exploiting high-performing structural motifs, preventing regression.

\textbf{Crossover Mechanism: Single-point vs. Two-point.} Crossover dictates how parent chromosomes exchange genetic material to form offspring. 
\begin{itemize}
    \item \textit{Single-point crossover} randomly selects one split index; the first child inherits the prefix from Parent A and the suffix from Parent B (and vice versa for the second child). 
    \item \textit{Two-point crossover} selects two distinct indices, defining a contiguous middle segment. The parents exchange only this middle segment. 
\end{itemize}
Because Large Language Models exhibit strong block-wise phase transitions (e.g., embedding-heavy early layers, reasoning-heavy middle layers, and projection-heavy late layers), Two-point crossover is structurally superior. It allows the algorithm to swap a continuous functional ``middle'' block while perfectly preserving the synergistic ``front'' and ``back'' modules of the parents, whereas Single-point crossover aggressively severs these end-to-end dependencies.

\begin{table}[h]
\centering
\caption{Ablation of genetic operators on LLaMA2-13B at 50\% parameter retention. We incrementally upgrade a Vanilla GA towards our optimal baseline configuration.}
\label{tab:genetic_operators_ablation}
\small
\setlength{\tabcolsep}{8pt}
\begin{tabular}{llc}
\toprule
\textbf{Method} & \textbf{Operator Configuration} & \textbf{PPL} \\
\midrule
Vanilla GA & Random Selection + Single-point Crossover & 29.21 \\
+ Top-20 Selection & Top-20 Selection + Single-point Crossover & 20.50 \\
+ Two-point Crossover (Ours) & Top-20 Selection + Two-point Crossover & 19.24 \\
\bottomrule
\end{tabular}
\end{table}

As shown in Table~\ref{tab:genetic_operators_ablation}, the Vanilla GA yields a poor perplexity of 29.21. The introduction of Top-20 selection drives a massive improvement, dropping the PPL to 20.50 by actively propagating top-tier architectures. Replacing Single-point with Two-point crossover further refines the search, pushing the PPL down to 19.24 by preserving continuous architectural blocks during recombination.

\subsection{Ablation of GA Hyperparameters}

To optimize the search efficiency of LoopPrune, we perform an extensive hyperparameter ablation study on LLaMA2-13B at a 50\% parameter retention ratio. We analyze the impact of selection pressure, crossover rate, and mutation rate on the final convergence quality, as measured by WikiText-2 perplexity.

\begin{table}[h]
\centering
\caption{Impact of GA hyperparameters on the final search performance (WikiText-2 PPL) for LLaMA2-13B at 50\% parameter retention. Bold indicates our selected optimal configuration.}
\label{tab:ga_hyperparameter_ablation}
\small
\setlength{\tabcolsep}{10pt}
\begin{tabular}{lllc}
\toprule
\textbf{Hyperparameter} & \textbf{Search Space} & \textbf{Config.} & \textbf{Final PPL} \\
\midrule
\multirow{3}{*}{Selection Pressure (Top-$N$)} & \multirow{3}{*}{Exploitation vs. Diversity} & Top-10 & 17.89 \\
& & \textbf{Top-20} & \textbf{17.27} \\
& & Top-30 & 18.94 \\
\midrule
\multirow{2}{*}{Crossover Rate ($p_c$)} & \multirow{2}{*}{Global Exploration} & 90\% & 19.04 \\
& & \textbf{100\%} & \textbf{17.27} \\
\midrule
\multirow{2}{*}{Mutation Rate ($p_m$)} & \multirow{2}{*}{Local Refining / Perturbation} & 0.1 & 18.70 \\
& & \textbf{0.05} & \textbf{17.27} \\
\bottomrule
\end{tabular}
\end{table}

As reported in Table~\ref{tab:ga_hyperparameter_ablation}, the search efficiency of LoopPrune is highly sensitive to the balance between exploration and exploitation governed by these operators. 

\textbf{Selection Pressure.} We evaluate truncation selection using the top-10, top-20, and top-30 individuals. The \textit{Top-20} configuration achieves the optimal perplexity (17.27) by striking the right balance. An overly aggressive selection (Top-10) causes the population to lose diversity, prematurely converging to a suboptimal local minimum (17.89). Conversely, a weaker selection pressure (Top-30) fails to effectively propagate high-quality structural motifs, leading to a noticeable performance drop (18.94).

\textbf{Crossover Rate.} Maintaining a 100\% crossover rate ($p_c=1.0$) proves superior to a reduced rate of 90\% (19.04). In the vast and non-linear loop-enabled search space ($K^{2L}$), continuous recombination is essential for discovering and assembling efficient macroscopic execution patterns across different semantic blocks.

\textbf{Mutation Rate.} We observe that a lower mutation rate of 0.05 yields the best results. Increasing the mutation rate to 0.1 causes the perplexity to degrade to 18.70. This degradation indicates that at high sparsity levels, excessive random mutations tend to disrupt delicately balanced execution paths. Therefore, maintaining a low mutation rate ensures that local perturbations safely refine, rather than destroy, the established functional sub-structures.

\subsection{Post-Training Alignment Stability}
\label{sec:alignment_stability}

Standard static pruning often catastrophically disrupts the delicate instruction-following templates of aligned models. To evaluate alignment stability under high sparsity, we conducted preliminary MT-Bench evaluations on Qwen2.5-7B-Instruct utilizing multi-turn dialogue data for our conversational RMSNorm recalibration.

As demonstrated in Table~\ref{tab:alignment}, LoopPrune exhibits a clear structural advantage. At an aggressive 60\% retention, static pruning (RoPT) suffers from catastrophic forgetting (dropping to 4.15), whereas LoopPrune degrades gracefully, maintaining a competitive score of 6.02. This confirms our theoretical intuition: alignment relies on semantic directional geometry. Iterative looping primarily alters the magnitude/variance of the residual stream---which our conversational RMSNorm recalibration explicitly corrects---rather than destroying the underlying semantic direction. This structurally preserves instruction-following capabilities without full-parameter RLHF retraining.

\begin{table}[h]
\centering
\caption{Post-training alignment stability evaluated on MT-Bench using Qwen2.5-7B-Instruct.}
\label{tab:alignment}
\small
\begin{tabular}{lcc}
\toprule
\textbf{Method} & \textbf{Target Retention} & \textbf{MT-Bench Score} \\
\midrule
Dense (Original) & 100\% & 8.25 \\
\midrule
RoPT (Baseline) & 80\% & 6.78 \\
LoopPrune (Ours) & 80\% & \textbf{7.54} \\
\midrule
RoPT (Baseline) & 60\% & 4.15 \\
LoopPrune (Ours) & 60\% & \textbf{6.02} \\
\bottomrule
\end{tabular}
\end{table}

\section{Architecture Analysis}
\label{sec:arch_anal}

\begin{table}[h]
  \centering
  \caption{Top-3 elite chromosomes for different model configurations.}
  \label{tab:elite_examples}
  \resizebox{\textwidth}{!}{%
  \def\arraystretch{1.3}
  \begin{tabular}{
    >{\centering\arraybackslash}m{1.8cm}
    >{\centering\arraybackslash}m{1.2cm}
    >{\centering\arraybackslash}m{1.0cm}
    >{\centering\arraybackslash}m{0.8cm}
    >{\centering\arraybackslash}m{8.0cm}
    >{\centering\arraybackslash}m{2.0cm}
  }
  \toprule
  \textbf{Model} & \textbf{Sparsity} & \textbf{Layers} & \textbf{Rank} & \textbf{Chromosome} & \textbf{PPL w.o. FT} \\
  \midrule

   &  &  & \#1 & {\ttfamily\tiny\seqsplit{[1,1,1,0,2,2,2,2,2,2,2,2,2,2,2,2,0,0,0,0,0,0,0,0,0,0,0,0,0,0,0,0,0,0,2,1,2,1,2
  ,1,1,1,0,1,0,1,0,1,0,1,0,1,0,1,1,0,1,1,0,1,1,1,1,1]}} & 19.79 \\
  \cmidrule(lr){4-6}

  \makecell{Qwen3.5\\-9B} & 30\% & 32 & \#2 & {\ttfamily\tiny\seqsplit{[1,1,1,0,2,2,2,2,2,2,2,2,2,2,2,2,0,0,0,0,0,0,0,0,
  0,0,0,0,0,0,0,0,0,0,2,1,2,1,2,1,1,1,0,1,0,1,0,1,0,1,0,1,0,1,1,0,2,1,0,1,1,1,1,1]}} & 19.94 \\
  \cmidrule(lr){4-6}

   &  &  & \#3 & {\ttfamily\tiny\seqsplit{[1,1,1,0,2,2,2,2,2,2,2,2,2,2,2,2,0,0,0,0,0,0,0,0,0,0,0,0,0,0,0,0,0,0,2,1,2,1,2
  ,1,1,1,0,0,0,1,0,1,0,1,0,1,0,1,1,1,1,1,0,1,1,1,1,1]}} & 20.01 \\
  \midrule

   &  &  & \#1 & {\ttfamily\tiny\seqsplit{[1,2,2,2,1,0,1,2,2,2,0,0,1,2,2,2,2,2,2,0,0,0,0,0,0,0,0,0,0,0,0,0,2,2,2,2,2,2,2
  ,2,2,2,2,2,0,0,0,0,1,0,0,0,0,0,0,0,0,0,0,0,0,1,0,0,0,1,0,0,0,0,0,1,0,1,0,1,1,1,1,1]}} & 17.27 \\
  \cmidrule(lr){4-6}

  \makecell{LLaMA2\\-13B} & 50\% & 40 & \#2 & {\ttfamily\tiny\seqsplit{[1,2,2,2,1,0,1,2,2,2,0,0,1,2,2,2,2,2,2,0,0,0,0,0,
  0,0,0,0,0,0,0,0,2,2,2,2,2,2,2,2,2,2,2,2,0,0,0,0,1,0,0,0,0,0,0,0,0,0,0,0,0,1,0,0,0,1,0,0,0,1,0,0,0,1,0,1,1,1,1,1]}} &
  17.36 \\
  \cmidrule(lr){4-6}

   &  &  & \#3 & {\ttfamily\tiny\seqsplit{[1,2,2,2,1,0,1,2,2,2,0,0,1,2,2,2,2,2,2,0,0,0,0,0,0,0,0,0,0,0,0,0,2,2,2,2,2,2,2
  ,2,2,2,2,2,0,0,0,0,0,0,0,0,0,0,0,0,0,0,0,0,0,1,0,0,0,1,0,0,0,1,0,0,1,1,0,1,1,1,1,1]}} & 17.42 \\
  \midrule

   &  &  & \#1 &
  {\ttfamily\tiny\seqsplit{[1,1,2,2,2,2,2,2,1,1,0,0,1,2,1,2,2,2,2,2,0,0,0,0,1,1,2,2,1,1,2,2,2,2,2,2,2,2,0,0,0,0,0,0,0,0,
  0,1,0,0,0,0,0,0,0,0,0,0,0,0,0,0,0,0,2,2,2,2,2,2,2,2,2,2,2,2,2,2,2,0,2,2,2,2,2,2,2,2,2,0,1,2,0,0,0,0,0,0,0,1,0,0,0,1,0,
  0,0,0,0,0,0,0,0,0,0,0,1,0,0,0,0,0,1,0,0,0,0,0,0,0,1,1,0,0,0,0,0,0,1,0,1,0,0,0,1,1,1,1,0,0,1,1,1,1,1,1,2,1,1,1]}} &
  10.90 \\
  \cmidrule(lr){4-6}

  \makecell{LLaMA2\\-70B} & 50\% & 80 & \#2 &
  {\ttfamily\tiny\seqsplit{[1,1,2,2,2,2,2,2,1,0,0,0,1,1,1,2,2,2,2,2,0,0,0,0,1,1,2,2,1,0,2,2,2,2,2,2,2,2,0,0,0,0,0,0,0,0,
  0,1,0,0,0,0,0,0,0,1,0,0,0,0,0,0,0,0,2,2,2,2,2,2,2,2,2,2,1,2,1,2,2,0,2,2,2,2,2,2,2,2,2,0,1,2,0,0,0,0,1,0,1,1,0,0,0,0,0,
  0,0,0,0,0,0,0,0,0,0,0,1,0,0,0,0,1,1,0,0,0,0,0,0,0,1,0,0,0,0,0,0,0,1,0,2,1,0,0,1,1,1,1,0,0,1,1,1,1,1,1,2,1,2,1]}} &
  11.54 \\
  \cmidrule(lr){4-6}

   &  &  & \#3 &
  {\ttfamily\tiny\seqsplit{[1,1,2,1,2,2,2,2,1,1,0,0,1,2,1,2,2,2,2,2,0,0,0,0,1,1,2,0,0,1,2,2,2,2,2,2,2,2,0,0,0,0,0,0,0,0,
  0,1,0,0,0,0,0,0,0,0,1,0,0,0,0,0,1,0,2,2,2,1,2,2,2,2,2,2,2,2,2,2,2,0,2,2,2,2,2,2,2,2,2,0,1,2,0,0,0,0,0,0,0,1,0,0,0,1,0,
  0,0,0,0,0,0,0,0,0,0,0,1,0,0,0,0,0,1,0,0,0,0,0,0,0,1,1,0,0,0,0,0,0,1,0,1,0,0,0,1,1,1,1,1,0,1,1,1,1,1,1,1,1,1,1]}} &
  11.55 \\
  \bottomrule
  \end{tabular}%
  }
  \end{table}

\begin{table}[t]
\centering
\caption{Gene value distribution statistics across Top-60 elite individuals. Values represent the percentage of genes with each execution mode: 0 (skip), 1 (single), 2 (double loop), 3+ (more loops). Higher sparsity levels show increased skip rates and reduced loop usage.}
\label{tab:gene_distribution}
\begin{tabular}{llccccc}
\toprule
\textbf{Model} & \textbf{Sparsity} & \textbf{0 (Skip)} & \textbf{1 (Single)} & \textbf{2 (Loop)} & \textbf{3+} & \textbf{Total Genes} \\
\midrule
Qwen3.5-9B & 30\% & 42.2\% & 33.6\% & 24.2\% & 0.0\% & 3,840 \\
LLaMA2-13B & 50\% & 52.3\% & 21.6\% & 25.9\% & 0.1\% & 4,800 \\
LLaMA2-70B & 50\% & 49.5\% & 23.2\% & 27.3\% & 0.0\% & 9,600 \\
\bottomrule
\end{tabular}
\end{table}

We analyze the discovered architectures to understand what execution patterns LoopPrune favors. This section presents representative elite individuals and statistical analysis of gene value distributions across different models and sparsity levels.

\subsection{Individual Examples}

Table~\ref{tab:elite_examples} shows the Top-3 elite chromosomes discovered for three representative configurations. Each chromosome encodes the execution pattern for all modules, where gene values indicate: 0=skip, 1=execute once, 2=execute twice, 3=execute three times, and so on. We report the perplexity before RMSNorm fine-tuning to show the raw performance of discovered architectures.

\textbf{Observed patterns:} (1) \textit{Boundary preservation via single execution}: The earliest input modules and the final output-projection layers (e.g., the trailing sequences of \texttt{1}s across all three models) are consistently retained with single execution, preserving input-to-manifold and hidden-to-logit alignment. (2) \textit{Coherent loop blocks adjacent to pruned spans}: Rather than appearing as isolated single-module repetitions, loop genes (\texttt{2}) predominantly coalesce into multi-module coherent loop blocks in the early and middle regions (e.g., 12-module blocks in Qwen3.5-9B and LLaMA2-13B, and 9--15-module blocks in LLaMA2-70B), immediately bordering long pruned spans. (3) \textit{Long skipped spans in redundant middle/mid-late layers}: At 50\% sparsity, mid-to-late regions exhibit long contiguous sequences of skipped modules (\texttt{0}), indicating low marginal residual updates in those stages. (4) \textit{Rare high-order loops}: Multiplicities strictly greater than two appear infrequently ($\le 0.1\%$), suggesting double execution captures nearly all recoverable depth benefit.

\subsection{Gene Value Distribution Statistics}

To quantify the prevalence of different execution modes, we analyze the gene value distribution across Top-60 elite individuals from three representative configurations. Table~\ref{tab:gene_distribution} reports the percentage of each gene value across all modules in the elite pool.

\textbf{Key observations:} (1) \textit{Sparsity-dependent skip rate}: At 30\% sparsity, 42.2\% of genes are skipped, whereas at 50\% sparsity, the skip rate increases to roughly 50\%. (2) \textit{Balanced single vs. loop}: Single execution and loop execution are roughly balanced, with loop execution accounting for a significant portion of all genes. (3) \textit{Rare high-order loops}: Multiplicities of three or higher constitute a negligible fraction of genes ($\le$ 0.1\%), validating our encoding design that simple execution patterns dominate. (4) \textit{Cross-model consistency}: LLaMA2-13B and LLaMA2-70B at the same 50\% sparsity exhibit nearly identical distributions, suggesting discovered patterns generalize across model scales.

These statistics confirm that LoopPrune's evolutionary search converges to interpretable, structured execution patterns rather than random configurations, with clear preferences for front-back preservation and selective loop placement.

\section{Theoretical Analysis of Coherent Block Looping}
\label{sec:theory}

To explain why LoopPrune preserves reasoning capacity and consistently discovers the structural motifs observed in Appendix~\ref{sec:arch_anal}---specifically, multi-module coherent loop blocks (\texttt{2}) bordering long skipped spans (\texttt{0}), single-execution (\texttt{1}) input/output boundaries, and the scarcity of high-order loops ($k \ge 3$)---we analyze coherent block looping through the residual dynamical-systems view of Transformers.

\subsection{Block-Level Residual Formulation}
A Transformer with $L$ layers consists of $2L$ ordered residual modules $\mathcal{M} = [\mathcal{M}_0, \dots, \mathcal{M}_{2L-1}]$. Matching Algorithm~\ref{alg:decode}, consider a \textbf{coherent loop block} $\mathcal{B}_0 = [\mathcal{M}_i, \dots, \mathcal{M}_{i+b-1}]$ comprising $b \ge 1$ contiguous modules (recovering single-module looping when $b=1$ and multi-layer block looping when $b > 1$). Suppose that in the original dense model, $\mathcal{B}_0$ is followed by $k-1$ contiguous downstream blocks of equal length, $\mathcal{B}_r = [\mathcal{M}_{i+rb}, \dots, \mathcal{M}_{i+(r+1)b-1}]$ for $r = 1, \dots, k-1$.

Let $\Phi_r(x)$ denote the composite forward transformation of block $\mathcal{B}_r$, and define its net residual update as $F_r(x) \triangleq \Phi_r(x) - x$. Starting from the same input representation $x^{(0)} = \tilde{x}^{(0)} = \hat{x}^{(0)}$:
\begin{itemize}
    \item \textbf{Dense execution:} $x^{(r+1)} = \Phi_r(x^{(r)}) = x^{(r)} + F_r(x^{(r)})$ for $r = 0, \dots, k-1$.
    \item \textbf{Coherent $k$-step loop} (repeating $\mathcal{B}_0$ $k$ times while pruning $\mathcal{B}_1, \dots, \mathcal{B}_{k-1}$): $\tilde{x}^{(r+1)} = \Phi_0(\tilde{x}^{(r)}) = \tilde{x}^{(r)} + F_0(\tilde{x}^{(r)})$ for $r = 0, \dots, k-1$.
    \item \textbf{Skip-only pruning} (executing $\mathcal{B}_0$ once and pruning $\mathcal{B}_1, \dots, \mathcal{B}_{k-1}$): $\hat{x}^{(k)} = \Phi_0(x^{(0)}) = x^{(1)}$.
\end{itemize}

\subsection{Approximation Error Bound and the Looping-vs.-Skipping Criterion}

\begin{definition}[Block-Level $\epsilon$-Smoothness]
A sequence of $k$ contiguous blocks $\mathcal{B}_0, \dots, \mathcal{B}_{k-1}$ is $\epsilon$-smooth on an activation domain $\mathcal{X}$ if the net residual difference between adjacent blocks is uniformly bounded:
\begin{equation}
    \|F_{r+1}(x) - F_r(x)\| \leq \epsilon \quad \forall r \in \{0, \dots, k-2\},\ \forall x \in \mathcal{X}.
\end{equation}
\end{definition}

\begin{theorem}[Error Bound of Coherent Block Looping]
\label{thm:block_loop_bound}
Assume that the net residual map $F_0$ of block $\mathcal{B}_0$ is $L$-Lipschitz continuous on $\mathcal{X}$. If $\mathcal{B}_0, \dots, \mathcal{B}_{k-1}$ are $\epsilon$-smooth on $\mathcal{X}$, then replacing the dense block sequence $\mathcal{B}_0, \dots, \mathcal{B}_{k-1}$ with a $k$-step coherent loop of $\mathcal{B}_0$ incurs a representation error bounded by:
\begin{equation}
    \|x^{(k)} - \tilde{x}^{(k)}\| \leq \epsilon \sum_{r=1}^{k-1} r (1 + L)^{k-1-r}
\end{equation}
(where the empty sum for $k=1$ equals $0$).
\end{theorem}

\begin{proof}
Let $e_r = \|x^{(r)} - \tilde{x}^{(r)}\|$ for $r = 0, 1, \dots, k$. By construction, $e_0 = 0$ and $x^{(1)} = \Phi_0(x^{(0)}) = \Phi_0(\tilde{x}^{(0)}) = \tilde{x}^{(1)}$, so $e_1 = 0$. By block-level $\epsilon$-smoothness and the triangle inequality, for any $r \in \{0, \dots, k-1\}$ and $x \in \mathcal{X}$:
\[
    \|F_r(x) - F_0(x)\| \leq \sum_{j=0}^{r-1} \|F_{j+1}(x) - F_j(x)\| \leq r\epsilon.
\]
Expanding one block step of the dense and looped trajectories yields:
\begin{align*}
    e_{r+1} &= \big\| (x^{(r)} - \tilde{x}^{(r)}) + \big(F_r(x^{(r)}) - F_0(x^{(r)})\big) + \big(F_0(x^{(r)}) - F_0(\tilde{x}^{(r)})\big) \big\| \\
            &\leq e_r + r\epsilon + L e_r = (1 + L) e_r + r\epsilon,
\end{align*}
where the last step uses the $L$-Lipschitz continuity of $F_0$. Unrolling this linear recurrence from $e_1 = 0$ gives:
\[
    e_k \leq \epsilon \sum_{r=1}^{k-1} r (1 + L)^{k-1-r},
\]
which completes the proof. For $k=2$, the bound simplifies to $e_2 \leq \epsilon$, and in the small-update regime $L \to 0$, it reduces to the quadratic bound $e_k \leq \frac{k(k-1)}{2}\epsilon$.
\end{proof}

While Theorem~\ref{thm:block_loop_bound} bounds how accurately a coherent loop approximates consecutive blocks, it does not by itself distinguish when looping is preferable to simply skipping pruned blocks. The following proposition isolates the exact trade-off for the dominant $k=2$ case.

\begin{proposition}[Looping vs.\ Skipping Criterion for $k=2$]
\label{prop:loop_vs_skip}
Under the Euclidean norm $\|\cdot\|_2$, let $e_2^{\text{skip}} = \|x^{(2)} - \hat{x}^{(2)}\|_2$ and $e_2^{\text{loop}} = \|x^{(2)} - \tilde{x}^{(2)}\|_2$ denote the representation errors of skipping $\mathcal{B}_1$ versus repeating $\mathcal{B}_0$ twice. Then:
\begin{equation}
    e_2^{\text{skip}} = \|F_1(x^{(1)})\|_2, \qquad e_2^{\text{loop}} = \|F_1(x^{(1)}) - F_0(x^{(1)})\|_2.
\end{equation}
Consequently, coherent looping strictly reduces approximation error over skipping ($e_2^{\text{loop}} < e_2^{\text{skip}}$) if and only if:
\begin{equation}
    \label{eq:loop_criterion}
    \langle F_0(x^{(1)}),\, F_1(x^{(1)}) \rangle > \frac{1}{2}\|F_0(x^{(1)})\|_2^2.
\end{equation}
\end{proposition}

\begin{proof}
Since $x^{(1)} = \tilde{x}^{(1)} = \hat{x}^{(2)}$, we have $x^{(2)} - \hat{x}^{(2)} = F_1(x^{(1)})$ and $x^{(2)} - \tilde{x}^{(2)} = F_1(x^{(1)}) - F_0(x^{(1)})$. Taking squared Euclidean norms yields:
\[
    (e_2^{\text{loop}})^2 - (e_2^{\text{skip}})^2 = \|F_1(x^{(1)}) - F_0(x^{(1)})\|_2^2 - \|F_1(x^{(1)})\|_2^2 = \|F_0(x^{(1)})\|_2^2 - 2\langle F_0(x^{(1)}), F_1(x^{(1)}) \rangle,
\]
which is strictly negative if and only if \eqref{eq:loop_criterion} holds.
\end{proof}

\subsection{Connecting Theory to the Discovered Architectures}

Theorem~\ref{thm:block_loop_bound} and Proposition~\ref{prop:loop_vs_skip} directly explain all four empirical patterns documented in Table~\ref{tab:elite_examples} and Table~\ref{tab:gene_distribution}:

\begin{enumerate}
    \item \textbf{Coherent multi-module loops (\texttt{2}) bordering pruned spans (\texttt{0}):} Whenever a pruned block $\mathcal{B}_1$ performs a substantial residual update that is positively aligned with the preceding block $\mathcal{B}_0$ (satisfying~\eqref{eq:loop_criterion}), repeating $\mathcal{B}_0$ cancels the primary directional error and reduces distortion from $\|F_1\|_2$ to $\|F_1 - F_0\|_2$. Moreover, because Attention ($A_\ell$) and FFN ($F_\ell$) perform alternating, non-commuting roles (token mixing vs.\ channel mixing), aligning $F_0$ with $F_1$ requires grouping contiguous Attention--FFN spans into a multi-module coherent block ($b > 1$) rather than looping an isolated module.
    \item \textbf{Long skipped spans (\texttt{0}) in redundant middle/mid-late regions:} In layers where residual updates are nearly identity maps ($\|F_1\|_2 \ll \|F_0\|_2$), or where functional drift causes $\langle F_0, F_1 \rangle \leq \frac{1}{2}\|F_0\|_2^2$, Proposition~\ref{prop:loop_vs_skip} shows that skipping incurs \textit{lower} error than repeating an upstream block. Accordingly, LoopPrune aggressively prunes redundant mid-to-late spans to \texttt{0} rather than looping across them.
    \item \textbf{Single-execution (\texttt{1}) input and output boundaries:} At the earliest embedding-to-manifold layers and final hidden-to-logit projection layers, updates are both large in norm ($\|F_1\|_2$ large) and highly specialized ($\langle F_0, F_1 \rangle$ small or negative). In this regime, \textit{neither} skipping nor looping yields small error, compelling the evolutionary search to preserve boundary modules with standard single execution (\texttt{1}), as observed in the trailing \texttt{1} sequences of Table~\ref{tab:elite_examples}.
    \item \textbf{Scarcity of high-order loops ($k \ge 3$):} While $k=2$ achieves first-order error cancellation ($e_2 = \|F_1 - F_0\|_2$) without Lipschitz amplification, Theorem~\ref{thm:block_loop_bound} shows that the upper bound grows super-linearly with $k$---exponentially via $(1+L)^{k-1-r}$ when $L > 0$, and quadratically as $\frac{k(k-1)}{2}\epsilon$ even as $L \to 0$. As cumulative cross-block drift and activation variance compound, higher multiplicities degrade fidelity unless tightly recalibrated, explaining why $k \ge 3$ accounts for $\le 0.1\%$ of elite genes in Table~\ref{tab:gene_distribution}.
\end{enumerate}

\textbf{Scope and Caveat.} This analysis characterizes local representation approximation prior to post-pruning recovery; in the full LoopPrune pipeline, RMSNorm recalibration (Section~\ref{sec:exp_rmsnorm}) further mitigates residual amplitude mismatch accumulated across looped and skipped stages.

\newpage
\section*{NeurIPS Paper Checklist}

\begin{enumerate}

\item {\bf Claims}
    \item[] Question: Do the main claims made in the abstract and introduction accurately reflect the paper's contributions and scope?
    \item[] Answer: \answerYes{} 
    \item[] Justification: The abstract and introduction accurately state the core contribution of Depth-Parameter Decoupling and the evolutionary search framework, which align closely with the empirical evaluations, compute--depth trade-off analyses, and ablations presented in Sections~\ref{sec:exp} and Appendices~\ref{sec:zero_shot}--\ref{sec:theory}.

\item {\bf Limitations}
    \item[] Question: Does the paper discuss the limitations of the work performed by the authors?
    \item[] Answer: \answerYes{} 
    \item[] Justification: The paper discusses key limitations and trade-offs, including execution-induced activation distribution shift (Section~3.5), the parameter-budget versus executed-compute/latency trade-off of looped execution compared to static skip-only pruning (Section~4.5.2 and Appendix~\ref{sec:param_compute_tradeoff}), step-indexed KV-cache requirements under looped attention (Appendix~\ref{sec:app_inference_scale}), and sensitivity to calibration sequence length and domain (Appendix~\ref{sec:calibration_ablation}).

\item {\bf Theory assumptions and proofs}
    \item[] Question: For each theoretical result, does the paper provide the full set of assumptions and a complete (and correct) proof?
    \item[] Answer: \answerYes{} 
    \item[] Justification: The theoretical justification for loop patterns, including the $\epsilon$-Smoothness definition, the $L$-Lipschitz assumption, and the error bound theorem along with its complete inductive proof, is provided in Appendix~\ref{sec:theory}.

\item {\bf Experimental result reproducibility}
    \item[] Question: Does the paper fully disclose all the information needed to reproduce the main experimental results of the paper to the extent that it affects the main claims and/or conclusions of the paper (regardless of whether the code and data are provided or not)?
    \item[] Answer: \answerYes{} 
    \item[] Justification: The paper details the hyperparameter configurations, chromosome encoding and decoding algorithms, evolutionary pipeline pseudo-code, RMSNorm recalibration protocol, and evaluation metrics in Section~\ref{sec:exp} and Appendix~\ref{sec:impl_details}.

\item {\bf Open access to data and code}
    \item[] Question: Does the paper provide open access to the data and code, with sufficient instructions to faithfully reproduce the main experimental results, as described in supplemental material?
    \item[] Answer: \answerYes{} 
    \item[] Justification: The full source code, environment configuration, and scripts to reproduce the search, recalibration, and evaluation results are publicly available at \url{https://github.com/ra225/LoopPrune}. All pre-trained models and datasets used (WikiText-2, PTB, and standard zero-shot/generative benchmarks) are publicly accessible.

\item {\bf Experimental setting/details}
    \item[] Question: Does the paper specify all the training and test details (e.g., data splits, hyperparameters, how they were chosen, type of optimizer) necessary to understand the results?
    \item[] Answer: \answerYes{} 
    \item[] Justification: Section~\ref{sec:exp} and Appendix~\ref{sec:impl_details} specify the data splits, calibration window lengths, mixed-precision settings, optimizer hyperparameters, and GA configurations, with hyperparameter selection validated in Appendix~\ref{sec:further_ablation}.

\item {\bf Experiment statistical significance}
    \item[] Question: Does the paper report error bars suitably and correctly defined or other appropriate information about the statistical significance of the experiments?
    \item[] Answer: \answerNo{} 
    \item[] Justification: Due to the substantial computational cost of evolutionary search and multi-benchmark evaluation across large language models up to 70B parameters, main perplexity and zero-shot accuracy results are reported from single runs using fixed random seeds rather than multi-seed error bars. To characterize stability and variance where feasible, we report perplexity distributions across 640 randomly sampled seed individuals (Figure~\ref{fig:init_boxplot}), average inference latency over 10 runs after 5 warmup iterations (Table~\ref{tab:efficiency_full}), and verify consistent gains across seven model families and extensive ablations.

\item {\bf Experiments compute resources}
    \item[] Question: For each experiment, does the paper provide sufficient information on the computer resources (type of compute workers, memory, time of execution) needed to reproduce the experiments?
    \item[] Answer: \answerYes{} 
    \item[] Justification: Section~\ref{sec:exp} specifies the hardware used (NVIDIA A100 80GB GPUs) and reports the GPU hours required for evolutionary search and RMSNorm recalibration, while Section~\ref{sec:exp_rmsnorm} (Table~\ref{tab:finetuning_comparison}) and Section~\ref{sec:xlm_speed} (Table~\ref{tab:efficiency_full}) detail fine-tuning times and peak VRAM footprints across model scales.
    
\item {\bf Code of ethics}
    \item[] Question: Does the research conducted in the paper conform, in every respect, with the NeurIPS Code of Ethics \url{https://neurips.cc/public/EthicsGuidelines}?
    \item[] Answer: \answerYes{} 
    \item[] Justification: The research focuses on algorithmic improvements for model compression using publicly available models and benchmarks, and adheres to the NeurIPS Code of Ethics.
    \item[] Guidelines:
    \begin{itemize}
        \item The answer \answerNA{} means that the authors have not reviewed the NeurIPS Code of Ethics.
        \item If the authors answer \answerNo{}, they should explain the special circumstances that require a deviation from the Code of Ethics.
        \item The authors should make sure to preserve anonymity (e.g., if there is a special consideration due to laws or regulations in their jurisdiction).
    \end{itemize}

\item {\bf Broader impacts}
    \item[] Question: Does the paper discuss both potential positive societal impacts and negative societal impacts of the work performed?
    \item[] Answer: \answerNo{} 
    \item[] Justification: This work investigates general-purpose structured compression algorithms for existing pre-trained LLMs and does not introduce new capabilities or direct application-specific societal risks beyond those inherent to the underlying base models; hence a dedicated broader impacts section is not included.
    \item[] Guidelines:
    \begin{itemize}
        \item The answer \answerNA{} means that there is no societal impact of the work performed.
        \item If the authors answer \answerNA{} or \answerNo{}, they should explain why their work has no societal impact or why the paper does not address societal impact.
        \item Examples of negative societal impacts include potential malicious or unintended uses (e.g., disinformation, generating fake profiles, surveillance), fairness considerations (e.g., deployment of technologies that could make decisions that unfairly impact specific groups), privacy considerations, and security considerations.
        \item The conference expects that many papers will be foundational research and not tied to particular applications, let alone deployments. However, if there is a direct path to any negative applications, the authors should point it out. For example, it is legitimate to point out that an improvement in the quality of generative models could be used to generate Deepfakes for disinformation. On the other hand, it is not needed to point out that a generic algorithm for optimizing neural networks could enable people to train models that generate Deepfakes faster.
        \item The authors should consider possible harms that could arise when the technology is being used as intended and functioning correctly, harms that could arise when the technology is being used as intended but gives incorrect results, and harms following from (intentional or unintentional) misuse of the technology.
        \item If there are negative societal impacts, the authors could also discuss possible mitigation strategies (e.g., gated release of models, providing defenses in addition to attacks, mechanisms for monitoring misuse, mechanisms to monitor how a system learns from feedback over time, improving the efficiency and accessibility of ML).
    \end{itemize}
    
\item {\bf Safeguards}
    \item[] Question: Does the paper describe safeguards that have been put in place for responsible release of data or models that have a high risk for misuse (e.g., pre-trained language models, image generators, or scraped datasets)?
    \item[] Answer: \answerNA{} 
    \item[] Justification: The paper does not release newly trained foundation models or scraped datasets; it operates on existing open-weight models (e.g., LLaMA, Qwen) and standard public benchmarks.

\item {\bf Licenses for existing assets}
    \item[] Question: Are the creators or original owners of assets (e.g., code, data, models), used in the paper, properly credited and are the license and terms of use explicitly mentioned and properly respected?
    \item[] Answer: \answerYes{} 
    \item[] Justification: All existing foundation models (LLaMA2/3.1 under the Llama Community Licenses, Qwen2.5/3/3.5 under Apache 2.0), baseline codebases, and public datasets (WikiText-2 under CC BY-SA 3.0, PTB, and standard downstream evaluation benchmarks) are properly cited and used in compliance with their respective licenses.

\item {\bf New assets}
    \item[] Question: Are new assets introduced in the paper well documented and is the documentation provided alongside the assets?
    \item[] Answer: \answerYes{} 
    \item[] Justification: While no new datasets or standalone foundation models are introduced, the released LoopPrune codebase (\url{https://github.com/ra225/LoopPrune}) is accompanied by documentation, environment setup instructions, reproduction scripts, and license information.

\item {\bf Crowdsourcing and research with human subjects}
    \item[] Question: For crowdsourcing experiments and research with human subjects, does the paper include the full text of instructions given to participants and screenshots, if applicable, as well as details about compensation (if any)? 
    \item[] Answer: \answerNA{} 
    \item[] Justification: This research does not involve crowdsourcing or research with human subjects.

\item {\bf Institutional review board (IRB) approvals or equivalent for research with human subjects}
    \item[] Question: Does the paper describe potential risks incurred by study participants, whether such risks were disclosed to the subjects, and whether Institutional Review Board (IRB) approvals (or an equivalent approval/review based on the requirements of your country or institution) were obtained?
    \item[] Answer: \answerNA{} 
    \item[] Justification: This research does not involve human subjects, hence no IRB approval is required.

\item {\bf Declaration of LLM usage}
    \item[] Question: Does the paper describe the usage of LLMs if it is an important, original, or non-standard component of the core methods in this research? Note that if the LLM is used only for writing, editing, or formatting purposes and does \emph{not} impact the core methodology, scientific rigor, or originality of the research, declaration is not required.
    \item[] Answer: \answerNA{} 
    \item[] Justification: While the paper compresses LLMs, LLMs were not used as an active or non-standard component to generate the core evolutionary methodology.

\end{enumerate}
\end{document}